\documentclass[11pt]{article}

\usepackage[final]{coling}
\usepackage{times}
\usepackage{latexsym}
\usepackage{titletoc}
\usepackage{fontawesome5} 
\usepackage[T1]{fontenc}
\usepackage{amsmath}
\usepackage{amssymb}

\usepackage[utf8]{inputenc}
\usepackage{booktabs}
\usepackage{multirow}
\usepackage{microtype}

\usepackage{inconsolata}

\usepackage{graphicx}

\title{ParameterWord: A Word-like System for Parametric Documents}

\author{
\textbf{Fengxian Ji}\textsuperscript{1,2}\thanks{These authors contributed equally.},
\textbf{Yuke Li}\textsuperscript{2}\footnotemark[1],
\textbf{Jingpu Yang}\textsuperscript{2},\\
\textbf{Junhong Liang}\textsuperscript{1},
\textbf{Fan Zhang}\textsuperscript{1},
\textbf{Yuxia Wang}\textsuperscript{3}\thanks{Corresponding authors.},
\textbf{Zhuohan Xie}\textsuperscript{1}\footnotemark[2] \\
\textsuperscript{1}MBZUAI, United Arab Emirates
\textsuperscript{2}Northeastern University, China
\textsuperscript{3}INSAIT\\
fengxian.ji@mbzuai.ac.ae, zhuohan.xie@mbzuai.ac.ae
}

\begin{document}
\maketitle

\begin{abstract}
With advances in document parameterization, parametric knowledge offers new possibilities for knowledge–model interaction.
Yet, maintaining parametric documents across revisions remains underexplored, raising an important and key question: 
\textit{can we organize, edit, and manage parameterized knowledge just as we would with Word documents?}
To this end, we propose \textbf{\textit{Parametr}}ic \textbf{\textit{Word}} 
(\textbf{\textit{ParameterWord}}), an interactive word-like system for parametric documents comprising three core components:
(i) \textbf{\textit{PW-Document}} organizes documents into global and local text blocks and schedule their compiled parameter blocks through Adaptive Rank Block
Scheduling (ARBS) for selective access and local updates, enabling Word-like operations on parametric documents.
(ii) \textbf{\textit{PW-Compiler}} compiles these text blocks and their revisions into parameter blocks, supporting different
knowledge representations (LoRA and KV) and compilation methods (gradient optimization and hypernetwork generation).
(iii) \textbf{\textit{PW-Studio}} provides an interface for users to directly edit, query, and manage parametric documents. 
We construct a parametric document operation dataset comprising 190 documents, 1,195 edit events, and 8,365 probes.
Across 380 sampled edit events, all locally optimized compiler variants achieve 100\% supervised target write accuracy and 64.34\%--90.26\% lifecycle operations accuracy. Activating the correct knowledge blocks yields 95.83\%--100\% accuracy on unseen paraphrases, demonstrating
the feasibility of ParameterWord and opening new possibilities for interacting with model-side knowledge as editable documents.

Code and Datas:
\faGithub~\href{https://github.com/FengxianJi/ParameterWord/}{Code}
\faDatabase~\href{https://github.com/FengxianJi/ParameterWord/data}{Dataset}
\faVideo~\href{https://github.com/FengxianJi/ParameterWord/blob/main/video/ParameterWord.mp4}{Video}

\end{abstract}

\begin{figure}[t]
    \centering
    \includegraphics[width=\columnwidth]{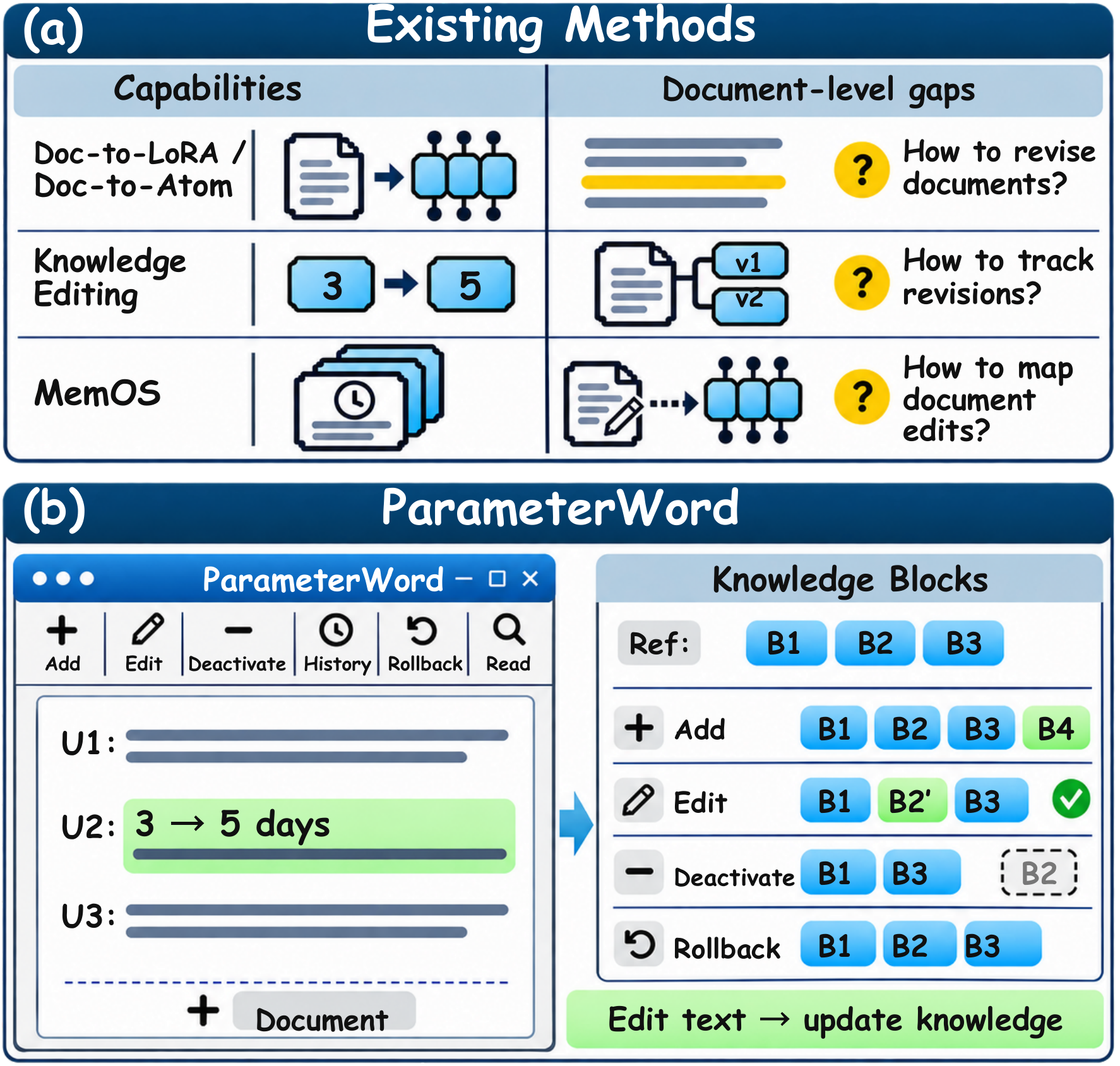}
\caption{Motivation of ParameterWord. (a) Existing approaches
address knowledge compilation, editing, and management separately.
(b) ParameterWord unifies these capabilities through Word-like
operations.}
    \label{fig:motivation}
\end{figure}

\section{Introduction}
\label{sec:intro}
Beyond pre-trained knowledge, large language models (LLMs)
typically access document knowledge through textual retrieval and context injection~\citep{lewis2020}.
In recent years, the development of document parameterization techniques has provided another way for knowledge to interact with models: through techniques such as context distillation and hypernetworks, document knowledge can be transformed into loadable knowledge representations on the model side~\citep{charakorn2025texttolora,caccia2025deepcontext}.
Among these, Doc-to-LoRA, D2L, directly generates document-specific LoRAs without per-document training~\citep{charakorn2026doctolora}, while Doc-to-Atom explores atomic knowledge representations and compositional access~\citep{diao2026doctoatom}. These advances open up new possibilities for interactive parametric document editing:
\textit{after document knowledge has been parameterized, can it still be organized, edited, and managed like a traditional Word document?}

Existing research on knowledge parameterization, knowledge editing, and memory management provides the technical foundation for this vision, exploring model-side knowledge generation and composition (e.g., Doc-to-LoRA and Doc-to-Atom~\citep{charakorn2026doctolora,diao2026doctoatom}), local knowledge editing~\citep{mitchell2021mend,fang2025alphaedit,wang2024wise,zeng2025,liu2026rilke}, and knowledge updating, version management, and scheduling (e.g., Version-aware MeMo and MemOS~\citep{li2026versionaware,li2025}).
However, in Word-like document editing scenarios, users need to maintain evolving documents and their corresponding model-side knowledge, rather than merely generate, compress, or modify individual pieces of knowledge. 
For example, replacing or deleting a document unit requires locating and updating or deactivating the corresponding model-side knowledge while preserving other knowledge and historical versions. 
Therefore, how to organize parametric knowledge, map document operations to knowledge operations, and verify whether knowledge updates take effect correctly is important.

As illustrated in Figure~\ref{fig:motivation}, to  realize a feasible parameterized version of “word,” one must consider the structures required by specific operations. Specifically, first, (1) \textit{Knowledge Block Organization and Scheduling:}
1. How to partition documents while preserving global semantics and local contextual dependencies and 2. reducing interference among knowledge blocks during joint reasoning.
Second, (2) \textit{Document Operation Mapping:} How to map text replacement and deletion to corresponding
parameter block operations while preserving unmodified
knowledge and historical versions.
Finally, (3) \textit{Knowledge Compilation:} How to effectively compile text blocks and their revisions
into parameter blocks, given that existing direct parameter
generation methods do not necessarily encode revised knowledge correctly.

To address these challenges, we propose \textbf{\textit{ParameterWord}}, a Word-like system for parametric documents.
(1) \textbf{\textit{PW-Document}} organizes global and local knowledge blocks based on document structure and knowledge distribution, employing ARBS for selective access and local updates to reduce inter-block interference.
(2) \textbf{\textit{Document Operation Mapping}} aligns document units with parameter blocks, enabling seven operations: writing, reading, local updates, logical deactivation, version switching, rollback, and recovery.
(3) \textbf{\textit{PW-Compiler}} supports LoRA and KV through gradient optimization and hypernetwork generation, with local refinement improving directly generated parameter blocks. 
These capabilities are accessible through \textbf{\textit{PW-Studio}}.
We further construct an evaluation dataset comprising 190 documents,
1,195 edit events, and 8,365 probes.
Experiments on 380 sampled edit events across two LLMs demonstrate
the feasibility of ParameterWord, with three locally optimized
compiler variants achieving 100\% supervised target write accuracy
and 64.34\%--90.26\% accuracy across lifecycle operations.
Overall, ParameterWord explores a new form of interaction
with model-side knowledge by treating parametric knowledge
as editable documents rather than static parameter artifacts.

Our contributions are fourfold:
\textbf{(i) ParameterWord Concept:} We introduce parametric knowledge as an editable document form, extending familiar Word-like operations to model-side knowledge;
\textbf{(ii) ParameterWord Framework:} We develop a unified framework integrating knowledge block organization, compilation, scheduling, and document operation mapping;
\textbf{(iii) PW-Studio:} We develop an interactive workbench that enables users to directly edit, query, and manage parametric documents;
\textbf{(iv) Evaluation Dataset:} We construct a dataset of parametric document operations: 190 documents, 1,195 edit events, and 8,365 probes.

\begin{figure*}[t]
 \centering
\includegraphics[width=\textwidth]{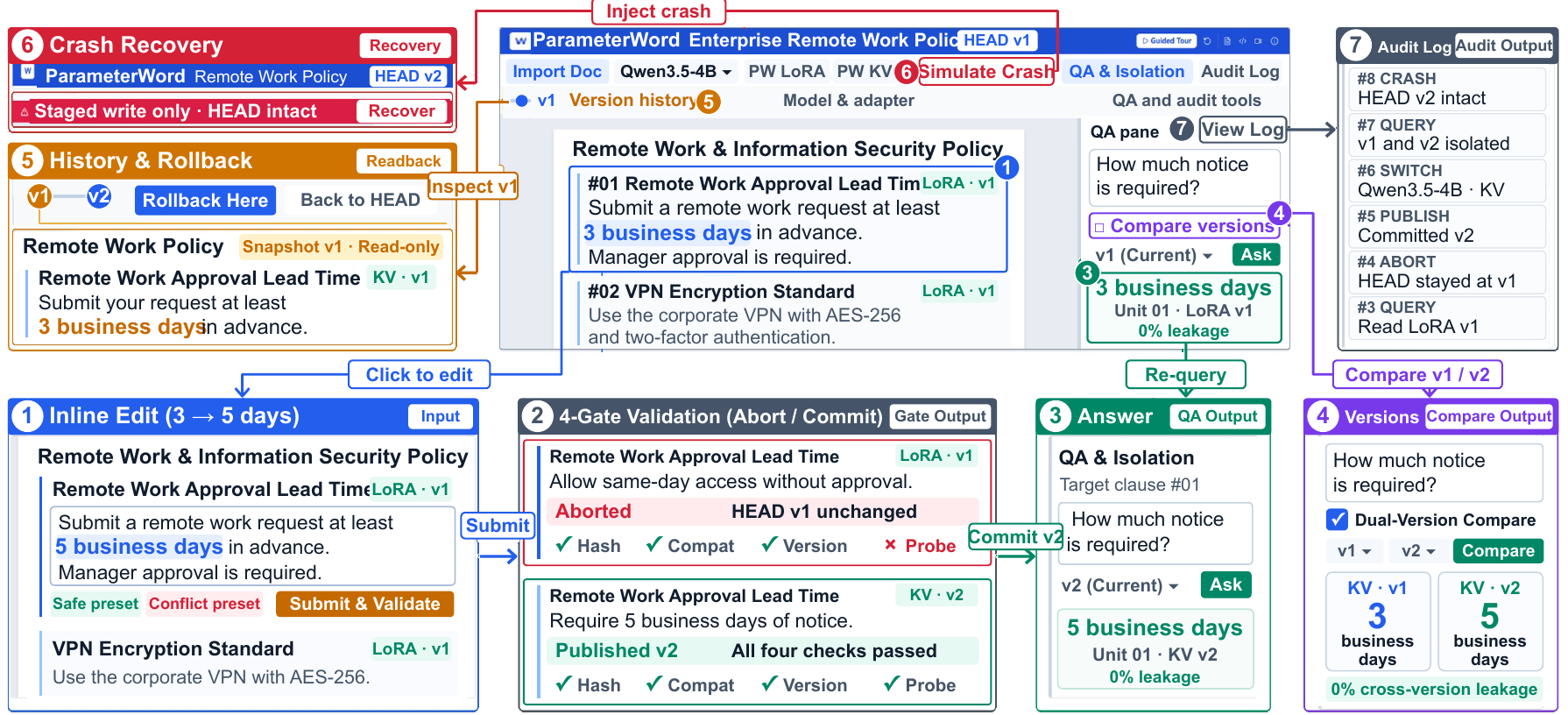}
   \caption{Interactive demonstration of ParameterWord in PW-Studio,
illustrating document editing, pre-commit validation, updated
knowledge access, version comparison, rollback, crash recovery,
and audit logging.}
    \label{fig:overview}
\end{figure*}

\section{Related Work}
\label{sec:related_work}
Existing research has explored knowledge parameterization, knowledge editing, and memory management, but a unified framework for parameterized document operations remains lacking.

\textbf{Parametric Knowledge Compilation.} In recent years, related research has parameterized documents using techniques such as context distillation and hypernetworks~\citep{charakorn2025texttolora,caccia2025deepcontext,su2025prag,eyuboglu2026cartridges}. Among them, Doc-to-LoRA enables rapid parameterization of document knowledge~\citep{charakorn2026doctolora}, Doc-to-Atom explores atomic representations of knowledge and compositional access~\citep{diao2026doctoatom}, and Code2LoRA further supports the continuous evolution of parameterized knowledge as code changes~\citep{hotsko2026}. These methods primarily focus on knowledge representation and generation~\citep{back2026loramemory,wei2026memorydecoder,zhou2026,ji2026pmd}, more importantly, while lacking editing and maintenance support for document-level applications.

\textbf{Knowledge Editing and Memory Management.} On the one hand, existing knowledge editing primarily studies how to update target knowledge in a model~\citep{meng2022rome,hartvigsen2022grace,wang2024wise,
zeng2025,liu2026rilke,thede2025wikibigedit} while preserving other knowledge as much as possible~\citep{cheng2026overridegap,hoy2025,shahid2026,aharon2026,
xu2024conflicts}, providing a technical foundation for modifying model knowledge~\citep{fleshman2025,luo2026}. On the other hand, memory management~\citep{gutierrez2024hipporag,stuhlmann2025,chhikara2025mem0,
su2026chronomem,ahmed2026,shen2026}, such as Version-aware MeMo, explores knowledge updates and version transactions~\citep{li2026versionaware}, while MemOS is dedicated to the unified management and scheduling of memories in different forms~\citep{li2025}. 
However, these model-memory-centric methods lack support for document editing operations, such as paragraph replacement and insertion, and intuitive page-level interaction, which ParameterWord integrates into a unified Word-like framework.

\section{ParameterWord Demo: PW-Studio}
We have implemented an interactive workbench, PW-Studio, that provides a Word-like experience for editing and maintaining parametric documents in Figure ~\ref{fig:overview}. System interface. The top toolbar supports switching among documents, base models, and knowledge carriers, as well as managing historical versions. The left side provides a document editing area, while the right side provides knowledge Q\&A, revision history, and audit records. Users can import documents, make partial edits, deactivate knowledge, validate and submit changes, and perform version switching, rollback, and isolated Q\&A. Interactive demonstration. As shown in Figure ~\ref{fig:overview}, using the remote work policy as an example, the user changes the application time from three working days in advance to five working days in advance. 
The system submits the new version after passing integrity, model compatibility, version consistency, and behavioral validation checks; otherwise, it rejects the update. Users can concurrently query both versions to obtain the corresponding answers, and use the version timeline to perform rollback, simulate crashes and recovery, and view operation logs. Additional interactive examples are provided in
Appendix~\ref{app:pw-studio}.

\begin{figure*}[t]
    \centering
    \includegraphics[width=\textwidth]{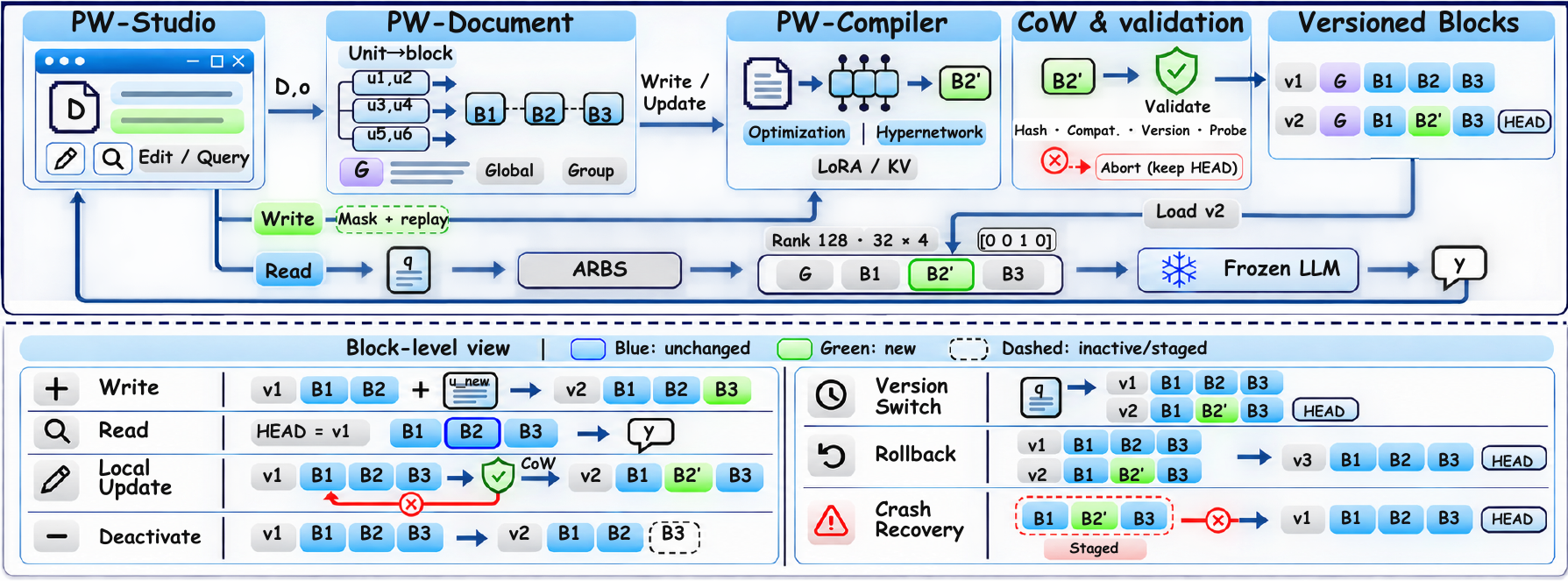}
    \caption{Overview of ParameterWord, illustrating knowledge
    organization, compilation, block scheduling, and the mapping
    of document operations to knowledge block operations.}
    \label{fig:framework}
\end{figure*}
\section{ParameterWord}
\label{sec:parameterword_system}

\subsection{Framework Overview}
\label{sec:framework_overview}
As illustrated in Figure~\ref{fig:framework},
ParameterWord maps document operations to knowledge block operations through PW-Document, PW-Compiler, and PW-Studio.
Given an input document $D$, a frozen LLM $f$, the current document
state $S_g$, and a user operation $o$, the process is formulated as $\mathcal{P}(f,D,S_g,o)=(S_{g'},y)$, where $g$ and $g'$ denote the document versions before and after the operation, and $y$ denotes the model response or operation feedback.
The framework decouples document organization from knowledge compilation, supporting diverse knowledge representations with method-specific training requirements.

\subsection{PW-Document: Parametric Documents}

\subsubsection{Knowledge Block Organization}
As shown in Figure~\ref{fig:framework}, PW-Document partitions
$D$ along section, paragraph, and sentence boundaries into
$K$ addressable units $D=(u_1,\ldots,u_K)$, where
$u_i=(\mathrm{id}_i,x_i,p_i)$ records its identifier, text,
and source position. 
These units are grouped into local text blocks $X_j$,
optionally accompanied by a global summary $X_0$.
PW-Compiler compiles them into knowledge blocks
$\mathcal{B}_g=\{b_{0,v_0},\ldots,b_{M,v_M}\}$,
where $M$ denotes the number of local blocks,
$v_j$ denotes the version of block $j$, and $b_{0,v_0}$
is optional.
Each block $b_{j,v}=(\phi_{j,v},m_{j,v})$ contains its knowledge
representation and metadata describing ownership, capacity,
and version. 
The document state is $S_g=(\mathcal{U}_g,\mathcal{M}_g)$,
where $\mathcal{U}_g$ records the current document units
and $\mathcal{M}_g(u_i)=b_{j,v}$ maps each active unit
to its corresponding knowledge block.
Block construction details and an illustrative example are
provided in Appendix~\ref{app:block-org}
and Figure~\ref{fig:pw-block-org}.

\subsubsection{Adaptive Rank Block Scheduling}
\label{sec:arbs}

As shown in Figure~\ref{fig:framework}, ARBS groups registered
questions $\mathcal{K}_g$ by evidence position to balance
knowledge distribution and preserve paragraph continuity.
\begin{equation}
\resizebox{0.85\columnwidth}{!}{$\displaystyle
\mathcal{G}^{*}
=
\operatorname*{arg\,min}_{\mathcal{G}\in\Pi_M(\mathcal{K}_g)}
\left[
\sum_{j=1}^{M}
\left(n_j-\frac{N}{M}\right)^2
+\lambda n_{\mathrm{intra}}(\mathcal{G})
\right]
$},
\label{eq:arbs_partition}
\end{equation}
where $\Pi_M$ contains contiguous partitions
$\mathcal{G}=(G_1,\ldots,G_M)$ preserving shared evidence
sentences, $N=|\mathcal{K}_g|$, $n_j=|G_j|$, and $\lambda$
penalizes $n_{\mathrm{intra}}$ within-paragraph cuts.

Shared LoRA blocks occupy disjoint rank intervals
$\mathcal{I}_b$, selectively activated by
\begin{equation}
\Delta h_{\ell,b}
=\frac{\alpha}{r}
B_\ell\operatorname{diag}(\boldsymbol{\mu}_b)A_\ell x,
\label{eq:arbs_activation}
\end{equation}
where $A_\ell,B_\ell$ are layer-$\ell$ LoRA factors,
$\alpha/r$ is the scaling factor, and
$(\boldsymbol{\mu}_b)_i=\mathbf{1}[i\in\mathcal{I}_b]$.
Independent blocks are accessed by index.
For query $q$, ARBS selects
$k^*=\operatorname*{arg\,max}_{k\in\mathcal{K}_g}s(q,k)$
and its owning block $b_g(k^*)$ using

\begin{equation}
\resizebox{0.85\columnwidth}{!}{$\displaystyle
s(q,k)=\cos(e_q,e_k)+\beta\cos(t_q,t_k)+\delta(q,k)
$},
\label{eq:arbs_routing}
\end{equation}

where $e,t$ denote semantic and lexical representations,
$\beta$ weights lexical similarity, and $\delta$ indicates
exact matches. Verified matches return cached responses;
otherwise, ARBS gathers additional evidence.
Local updates restrict parameter changes to the owning block
and replay its remaining facts. ARBS requires no additional
training (Appendix~\ref{app:arbs}).

\subsection{Operations on Parametric Documents}
\label{sec:document_operations}

Figure~\ref{fig:framework} illustrates seven document operations
and their corresponding knowledge block transitions.
Writing a new unit updates
$\mathcal{U}_{g'}=\mathcal{U}_g\cup\{u_i\}$ and
$\mathcal{M}_{g'}=\mathcal{M}_g\cup\{u_i\mapsto b_{j,v}\}$.
Insertion into an existing block follows the local update
procedure. Reading and request-scoped version switching
preserve the current state ($S_{g'}=S_g$).

Local updates revise the unit record and recompile its
owning block $b=\mathcal{M}_g(u_i)$ into $b'$.
Copy-on-write (CoW) updates the affected bindings as
\begin{equation}
\mathcal{M}_{g'}(u)=
\begin{cases}
b', & \mathcal{M}_g(u)=b,\\
\mathcal{M}_g(u), & \text{otherwise}.
\end{cases}
\label{eq:cow-mapping}
\end{equation}
Failed pre-commit validation retains $S_g$.
Logical deactivation removes the target unit's active binding
while preserving historical blocks.
Rollback restores historical state $S_h$ under a new version
($S_{g'}=S_h$).
Crash recovery restores the last committed state and
isolates uncommitted blocks.

\subsection{PW-Compiler: Knowledge Compilation}

As shown in Figure~\ref{fig:framework}, PW-Compiler compiles
text blocks and their revisions into candidate knowledge blocks:
\begin{equation}
b_{j,v}=
\mathcal{C}_f(X_j,m_j^{\mathrm{cfg}};
\xi_j,b_j^{\mathrm{prev}}),
\label{eq:knowledge_compilation}
\end{equation}
where $X_j$ denotes the input text block,
$m_j^{\mathrm{cfg}}$ specifies the knowledge representation,
capacity, and parameter ownership, and $\xi_j$ and
$b_j^{\mathrm{prev}}$ optionally provide question--answer
supervision and the previous block version, respectively.
PW-Compiler supports gradient-based optimization and
hypernetwork-based generation. Direct hypernetwork generation
avoids per-document training, while local refinement of
generated parameters can improve write accuracy.
Details are provided in Appendix~\ref{app:compiler}.

\begin{table*}[!t]
\centering
\scriptsize
\setlength{\tabcolsep}{0.7pt}
\renewcommand{\arraystretch}{0.4}
\caption{Parametric document operations over 380 edits across
75 documents. Entries report five-group means (\%) and sample
variances. U = unsupported; N/A = no update path;
* = direct D2L generation without refinement.}
\label{tab:main-nogate-abs}
\newcommand{\pwstatcell}[2]{\mbox{#1\raisebox{-2.2pt}{\fontsize{5.5}{6}\selectfont #2}}}
\begin{tabular*}{\textwidth}{@{\extracolsep{\fill}}l*{10}{c}@{}}
\toprule
\textbf{Method}
& \multicolumn{1}{c}{\textbf{Knowledge Access}}
& \multicolumn{4}{c}{\textbf{Write Quality}}
& \multicolumn{4}{c}{\textbf{Versioning}}
& \multicolumn{1}{c}{\textbf{Isolation}} \\
\cmidrule(lr){2-2}\cmidrule(lr){3-6}\cmidrule(lr){7-10}\cmidrule(l){11-11}
& \textbf{F1} $\uparrow$
& \textbf{F2} $\uparrow$ & \textbf{F3} $\uparrow$ & \textbf{F4} $\uparrow$ & \textbf{F5} $\downarrow$
& \textbf{F6} $\uparrow$ & \textbf{F7} $\uparrow$ & \textbf{F8} $\uparrow$ & \textbf{F9} $\uparrow$
& \textbf{F10} $\uparrow$ \\
\midrule
\multicolumn{11}{@{}l}{\textbf{Qwen3.5-4B}} \\
RAG & \pwstatcell{61.49}{119.34} & \pwstatcell{23.68}{157.56} & \pwstatcell{65.35}{172.08} & \pwstatcell{57.89}{126.30} & \pwstatcell{77.37}{170.02} & \pwstatcell{28.68}{115.12} & \pwstatcell{43.16}{123.27} & \pwstatcell{20.00}{99.07} & \pwstatcell{21.58}{100.92} & \pwstatcell{18.05}{25.33} \\
\addlinespace[2pt]
RAG + CoW & \pwstatcell{60.31}{142.33} & \pwstatcell{22.37}{155.82} & \pwstatcell{64.30}{205.70} & \pwstatcell{57.46}{132.35} & \pwstatcell{78.68}{159.63} & \pwstatcell{28.68}{118.64} & \pwstatcell{43.16}{130.19} & \pwstatcell{30.00}{123.27} & \pwstatcell{29.47}{177.11} & \pwstatcell{40.36}{138.24} \\
\addlinespace[2pt]
Static LoRA & \pwstatcell{16.84}{25.83} & N/A & N/A & N/A & N/A & U & U & U & U & U \\ \\
\addlinespace[2pt]
Doc-to-LoRA & \pwstatcell{54.87}{112.71} & \pwstatcell{0.00}{0.00} & \pwstatcell{55.35}{136.52} & \pwstatcell{54.82}{109.36} & \pwstatcell{100.00}{0.00} & \pwstatcell{14.91}{14.42} & \pwstatcell{10.53}{14.72} & \pwstatcell{3.16}{1.39} & \pwstatcell{3.68}{2.94} & \pwstatcell{25.30}{9.59} \\
\addlinespace[2pt]
Doc-to-LoRA + CoW & \pwstatcell{54.87}{112.71} & \pwstatcell{0.00}{0.00} & \pwstatcell{55.35}{136.52} & \pwstatcell{54.82}{109.36} & \pwstatcell{100.00}{0.00} & \pwstatcell{14.91}{14.42} & \pwstatcell{28.42}{12.64} & \pwstatcell{7.63}{13.33} & \pwstatcell{8.42}{2.25} & \pwstatcell{25.30}{9.59} \\
\addlinespace[2pt]
\midrule
\textbf{PW-LoRA} & \pwstatcell{\textbf{61.97}}{150.73} & \pwstatcell{\textbf{100.00}}{0.00} & \pwstatcell{\textbf{65.61}}{168.38} & \pwstatcell{59.65}{82.72} & \pwstatcell{\textbf{9.21}}{34.63} & \pwstatcell{66.60}{39.43} & \pwstatcell{74.47}{43.80} & \pwstatcell{88.95}{3.98} & \pwstatcell{88.16}{11.25} & \pwstatcell{77.97}{28.50} \\
\addlinespace[2pt]
\textsuperscript{*}\textbf{PW-LoRA (D2L)} & \pwstatcell{61.45}{133.18} & \pwstatcell{0.00}{0.00} & \pwstatcell{64.47}{148.41} & \pwstatcell{54.30}{113.05} & \pwstatcell{100.00}{0.00} & \pwstatcell{18.68}{25.54} & \pwstatcell{33.16}{21.12} & \pwstatcell{10.79}{5.54} & \pwstatcell{10.00}{7.44} & \pwstatcell{29.54}{38.65} \\
\addlinespace[2pt]
\textbf{PW-LoRA (D2L\_train)} & \pwstatcell{\textbf{61.97}}{150.73} & \pwstatcell{\textbf{100.00}}{0.00} & \pwstatcell{\textbf{65.61}}{168.38} & \pwstatcell{\textbf{59.74}}{81.41} & \pwstatcell{9.74}{37.74} & \pwstatcell{\textbf{66.98}}{24.03} & \pwstatcell{\textbf{74.74}}{39.30} & \pwstatcell{\textbf{90.26}}{10.04} & \pwstatcell{\textbf{88.95}}{10.04} & \pwstatcell{\textbf{78.29}}{25.68} \\
\addlinespace[2pt]
\textbf{PW-KV} & \pwstatcell{\textbf{61.97}}{150.73} & \pwstatcell{\textbf{100.00}}{0.00} & \pwstatcell{\textbf{65.61}}{168.38} & \pwstatcell{59.65}{83.20} & \pwstatcell{9.47}{39.30} & \pwstatcell{64.34}{29.55} & \pwstatcell{73.16}{26.49} & \pwstatcell{85.26}{19.39} & \pwstatcell{83.95}{2.94} & \pwstatcell{76.44}{23.18} \\
\addlinespace[2pt]
\midrule
\midrule
\multicolumn{11}{@{}l}{\textbf{Llama-3.1-8B}} \\
RAG & \pwstatcell{55.61}{52.22} & \pwstatcell{25.53}{113.04} & \pwstatcell{58.86}{75.42} & \pwstatcell{51.05}{73.17} & \pwstatcell{78.69}{60.07} & \pwstatcell{25.28}{86.07} & \pwstatcell{40.00}{109.59} & \pwstatcell{17.63}{42.98} & \pwstatcell{18.95}{61.97} & \pwstatcell{13.93}{29.25} \\
\addlinespace[2pt]
RAG + CoW & \pwstatcell{44.74}{20.49} & \pwstatcell{14.47}{49.34} & \pwstatcell{46.14}{48.90} & \pwstatcell{43.25}{8.14} & \pwstatcell{86.84}{38.95} & \pwstatcell{20.57}{28.21} & \pwstatcell{30.79}{52.46} & \pwstatcell{18.95}{36.88} & \pwstatcell{17.11}{38.95} & \pwstatcell{27.37}{53.64} \\
\addlinespace[2pt]
Static LoRA & \pwstatcell{16.01}{5.51} & N/A & N/A & N/A & N/A & U & U & U & U & U \\ \\
\addlinespace[2pt]
Doc-to-LoRA & \pwstatcell{43.86}{22.68} & \pwstatcell{0.00}{0.00} & \pwstatcell{43.16}{45.65} & \pwstatcell{44.04}{22.66} & \pwstatcell{100.00}{0.00} & \pwstatcell{11.13}{15.75} & \pwstatcell{8.95}{6.41} & \pwstatcell{2.37}{1.21} & \pwstatcell{3.95}{3.46} & \pwstatcell{20.15}{16.03} \\
\addlinespace[2pt]
Doc-to-LoRA + CoW & \pwstatcell{43.86}{22.68} & \pwstatcell{0.00}{0.00} & \pwstatcell{43.16}{45.65} & \pwstatcell{44.04}{22.66} & \pwstatcell{100.00}{0.00} & \pwstatcell{11.13}{15.75} & \pwstatcell{22.37}{6.93} & \pwstatcell{6.84}{20.26} & \pwstatcell{7.37}{2.25} & \pwstatcell{20.15}{16.03} \\
\addlinespace[2pt]
\midrule
\textbf{PW-LoRA} & \pwstatcell{\textbf{56.54}}{87.01} & \pwstatcell{\textbf{100.00}}{0.00} & \pwstatcell{59.12}{154.80} & \pwstatcell{54.74}{67.56} & \pwstatcell{13.42}{22.85} & \pwstatcell{\textbf{66.60}}{26.97} & \pwstatcell{\textbf{70.79}}{47.96} & \pwstatcell{\textbf{89.47}}{14.72} & \pwstatcell{\textbf{88.68}}{7.44} & \pwstatcell{\textbf{74.75}}{19.38} \\
\addlinespace[2pt]
\textsuperscript{*}\textbf{PW-LoRA (D2L)} & \pwstatcell{45.26}{24.49} & \pwstatcell{0.26}{0.35} & \pwstatcell{41.75}{90.07} & \pwstatcell{24.12}{28.95} & \pwstatcell{100.00}{0.00} & \pwstatcell{10.94}{2.94} & \pwstatcell{26.05}{22.85} & \pwstatcell{9.21}{20.78} & \pwstatcell{7.89}{4.33} & \pwstatcell{22.76}{21.85} \\
\addlinespace[2pt]
\textbf{PW-LoRA (D2L\_train)} & \pwstatcell{\textbf{56.54}}{87.01} & \pwstatcell{\textbf{100.00}}{0.00} & \pwstatcell{\textbf{59.21}}{154.57} & \pwstatcell{\textbf{55.00}}{68.73} & \pwstatcell{13.42}{15.93} & \pwstatcell{\textbf{66.60}}{26.97} & \pwstatcell{\textbf{70.79}}{47.96} & \pwstatcell{89.21}{16.79} & \pwstatcell{\textbf{88.68}}{7.44} & \pwstatcell{\textbf{74.75}}{19.38} \\
\addlinespace[2pt]
\textbf{PW-KV} & \pwstatcell{\textbf{56.54}}{87.01} & \pwstatcell{\textbf{100.00}}{0.00} & \pwstatcell{59.12}{154.80} & \pwstatcell{54.82}{64.64} & \pwstatcell{\textbf{13.16}}{21.64} & \pwstatcell{\textbf{66.60}}{26.97} & \pwstatcell{\textbf{70.79}}{47.96} & \pwstatcell{\textbf{89.47}}{14.72} & \pwstatcell{\textbf{88.68}}{7.44} & \pwstatcell{\textbf{74.75}}{19.38} \\
\addlinespace[2pt]
\bottomrule
\end{tabular*}
\end{table*}

\section{Experiments}
\label{sec:experiments}

\subsection{Experimental Setup}
\textbf{Dataset.}
Our dataset comprises 190 documents, 1,195 edit events,
and 8,365 probes. The test set contains 75 documents and
380 edits, organized into five groups of equal size.
Each edit includes one target and six control probes.
We report the mean and sample variance across groups.
Dataset construction and statistics are provided in
Appendix~\ref{app:dataset}, Figure~\ref{fig:pw-dataset-flow}, and Table~\ref{tab:pw-corpus}. 
\textbf{Evaluation Metrics.}
Behavioral accuracy is scored by normalized exact match (EM).
We report (i) \textbf{Knowledge Access (F1 $\uparrow$)},
pre-update control-read accuracy on intact source contexts,
(ii) \textbf{Write Quality (F2--F5)}, covering target write
accuracy (F2 $\uparrow$), preserve/boundary control accuracy
(F3/F4 $\uparrow$), and unsafe-commit rate
(F5 $\downarrow$, where target writing fails or any control
regresses), (iii) \textbf{Versioning (F6--F9 $\uparrow$)},
covering selective deactivation (F6), historical replay (F7),
rollback-and-continue (F8), and crash recovery (F9), and
(iv) \textbf{Isolation (F10 $\uparrow$)}, exact-match accuracy
across $m_d=\min(4,E_d)$ concurrent sessions bound to distinct
historical versions, where $E_d$ denotes the number of edits
in document $d$. Detailed metric definitions are provided in
Appendix~\ref{app:pw-metrics}.

\textbf{Baseline.}
ParameterWord is evaluated against five baselines: RAG, RAG + CoW, Static LoRA, Doc-to-LoRA, and Doc-to-LoRA + CoW, on Qwen3.5-4B and Llama-3.1-8B. Baseline configurations are detailed in Appendix~\ref{app:baseline-rerun}.

\textbf{PW-Compiler Settings.}
In the main experiments, we compile one block per edit
and keep the backbone frozen.
ARBS selects blocks at read time without training,
with source-assisted fallback when needed.
\textbf{PW-LoRA} learns separate rank-32 updates to the query
and value projections in the final attention layer.
\textbf{PW-LoRA (D2L\_train)} uses a frozen Doc-to-LoRA
hypernetwork to generate rank-8
updates to the feed-forward down-projections in all 32 layers
from the revised evidence sentence. All updates remain active
during fitting, but we refine only the final layer's factor pair.
The starred PW-LoRA (D2L) variant skips refinement.
\textbf{PW-KV} learns a prefix of 32 key--value pairs per KV
head in the final attention layer.
For each of the three locally optimized compilers, we pair
the registered question $q_j$ with the masked document
$D^{\mathrm{cut}}$ and supervise the replacement answer
$a_j'$, using $\xi_j=(q_j,a_j')$.
We minimize
$\mathcal{L}_b = \mathcal{L}_{\mathrm{tgt}}^{\mathrm{eos}}
+ \lambda_{\mathrm{KL}}\mathcal{L}_{\mathrm{KL}}
+ \lambda_{\mathrm{L2}}\mathcal{L}_{\mathrm{reg}}$.
Target cross-entropy weights the end-of-sequence token three
times as heavily as each answer token. On generic anchor
questions, we minimize $D_{\mathrm{KL}}(p_{\mathrm{base}}\Vert p_b)$,
where $p_b$ denotes the output distribution with block $b$
active. The regularizer averages the mean squared entries
of the trainable tensors in block $b$.
The regularizer averages
the mean squared entries of the trainable tensors in block $b$. We exclude all six edit-specific control questions from fitting. Appendix~\ref{app:compiler} and Table~\ref{tab:pw-compiler-hp} detail initialization, anchor sampling, and optimization. Reading protocols and routing configurations are detailed
in Appendix~\ref{app:pw-d2l}.

\subsection{Main Result}
Across 380 edit events on two backbones
Table~\ref{tab:main-nogate-abs}, all three optimized PW-Compiler
implementations achieve 100\% supervised target write accuracy (F2),
with unsafe-commit rates of 9.21\%--13.42\% (F5) and lifecycle
maintenance accuracy of 64.34\%--90.26\% (F6--F10).
(1) Knowledge Editing and Maintenance.
Direct D2L generation achieves only 0\%--0.26\% target accuracy,
while local refinement improves it to 100\% under identical
reading settings Table~\ref{tab:pw-d2l-matched}, suggesting that
knowledge parameterization does not guarantee effective editing.
Moreover, CoW improves several lifecycle metrics without improving
write accuracy, while successful writes can still degrade other
knowledge. These findings motivate the integration of knowledge
compilation, editing, and maintenance.
(2) Framework Feasibility.
On unseen question paraphrases, activating the correct block
achieves 95.83\%--100\% accuracy, compared with 0\% when the block
is disabled or incorrectly selected Table~\ref{tab:supp-blocks}.
ARBS automatically selects the correct registered key for
71--72 of 72 paraphrases in Table~\ref{tab:matched-read}.
With models loaded, single-unit updates take 1.35--2.58\,s,
while rollback takes only 9.6--25.5\,ms
Table~\ref{tab:supp-time}, Appendix~\ref{app:supp-study},
demonstrating the potential for interactive parametric document
maintenance.

\subsection{Ablation Study}
We evaluate two core mechanisms: adaptive block scheduling
and pre-commit validation.
For ARBS, selective activation improves QA accuracy
from 83.3\% to 95.4\%, while intra-block replay improves
paraphrase preservation from 36/111 to 106/111
(Table~\ref{tab:arbs-routers}, Appendix~\ref{app:arbs-experiments}).
For pre-commit validation, we compare five settings under
direct activation with 384 proposals per configuration.
As shown in Table~\ref{tab:gate_ablation},
Full Gate reduces unsafe acceptance from 100\%
to 54.04\%--80.22\%, while Conditional Gate retains
more effective updates at the cost of higher unsafe acceptance, revealing a trade-off between update safety and effectiveness.
In PW-Studio, all 288 stale requests were rejected,
and all 171 published revisions were successfully
rolled back in Appendix~\ref{app:live-validation}.

\begin{table}[t]
\centering
\caption{Gate replay under direct activation with 384 proposals per configuration. UA is the percentage of unsafe proposals accepted. EU is the percentage of all proposals accepted without an observed failure.}
\label{tab:gate_ablation}
\setlength{\tabcolsep}{2pt}
\renewcommand{\arraystretch}{0.5}
\resizebox{\columnwidth}{!}{%
\begin{tabular}{@{}l*{6}{c}@{}}
\toprule
& \multicolumn{2}{c}{\textbf{PW-LoRA}}
& \multicolumn{2}{c}{\textbf{PW-LoRA\textsubscript{D2L\_train}}}
& \multicolumn{2}{c}{\textbf{PW-KV}} \\
\cmidrule(lr){2-3}\cmidrule(lr){4-5}\cmidrule(lr){6-7}
\textbf{Validation} & UA $\downarrow$ & EU $\uparrow$ & UA $\downarrow$ & EU $\uparrow$ & UA $\downarrow$ & EU $\uparrow$ \\
\midrule
\multicolumn{7}{@{}l}{\textbf{Qwen3.5-4B}} \\
No Gate & 100.00 & 76.30 & 100.00 & 29.17 & 100.00 & 82.03 \\
Scope Only & 96.70 & 72.66 & 95.96 & 27.60 & 92.75 & 78.91 \\
Behavioral Only & 82.42 & 65.36 & 55.51 & 18.49 & 86.96 & 74.74 \\
Full Gate & \textbf{80.22} & 61.98 & \textbf{54.04} & 17.19 & \textbf{79.71} & 71.88 \\
Conditional Gate & 82.42 & 64.32 & 54.78 & 17.97 & 86.96 & 74.22 \\
\midrule
\multicolumn{7}{@{}l}{\textbf{Llama-3.1-8B}} \\
No Gate & 100.00 & 85.68 & 100.00 & 64.06 & 100.00 & 57.03 \\
Scope Only & 98.18 & 81.51 & 96.38 & 60.94 & 96.97 & 53.91 \\
Behavioral Only & 81.82 & 74.48 & 73.91 & 51.30 & 69.09 & 42.19 \\
Full Gate & \textbf{80.00} & 71.61 & \textbf{70.29} & 48.96 & \textbf{66.67} & 40.36 \\
Conditional Gate & 81.82 & 73.44 & 73.91 & 50.00 & 67.27 & 41.93 \\
\bottomrule
\end{tabular}%
}
\end{table}

\section{Conclusion}

ParameterWord introduces a Word-like system that integrates knowledge block organization, compilation, and interactive operations for parametric documents.
PW-Studio supports validated edits and version control.
Optimized compilers achieve 100\% supervised target write accuracy and 95.83\%--100\% paraphrase accuracy with correct block activation.
Experiments across backbones and compiler variants demonstrate its feasibility in knowledge editing, selective access, and version management, opening new possibilities for interacting with model-side knowledge as editable and reusable documents.
\clearpage


\section*{Acknowledgments}
We thank Zhuohan Xie for his support and endorsement of this project. Fengxian Ji conceived the core idea and designed most of the experiments. Yuke Li conducted the early exploration and contributed significantly to advancing the project.


\bibliography{custom}

\clearpage
\appendix
\onecolumn

\startcontents[appendices]
\begin{center}
    {\Large\scshape Appendix Contents}
\end{center}

\vspace{-0.5em}
\noindent\rule{\textwidth}{0.5pt}
\vspace{-0.5em}

\titlecontents{section}
  [0em]
  {\bfseries}
  {\contentslabel{1.8em}}
  {}
  {\hfill\contentspage}

\titlecontents{subsection}
  [1.8em]
  {\normalfont}
  {\contentslabel{2.8em}}
  {}
  {\titlerule*[0.7em]{.}\contentspage}

\titlecontents{subsubsection}
  [4.6em]
  {\normalfont}
  {\contentslabel{3.8em}}
  {}
  {\titlerule*[0.7em]{.}\contentspage}

\printcontents[appendices]{}{1}[3]{}

\vspace{-0.8em}
\noindent\rule{\textwidth}{0.5pt}

\twocolumn
\section{Limitations}
(i) Evaluation Scope.
Our main evaluation covers 380 edit events across 75 documents
and two LLM backbones. Target write accuracy reflects
supervised knowledge writing rather than generalization
to unseen queries.
(ii) Knowledge Compilation.
The current implementations use fixed-capacity LoRA/KV
blocks, with gradient-based compilation introducing
additional optimization costs. Dynamic capacity allocation
and complex cross-block dependencies remain underexplored.
(iii) System Scalability.
ParameterWord currently activates at most one knowledge
block per request. Lifecycle experiments use deterministic
version and unit bindings, while large-scale deployment,
automatic routing, and more complex document operations
require further investigation.

\section{Knowledge Block Organization}
\label{app:block-org}

\begin{figure*}[t]
    \centering
    \includegraphics[width=\textwidth]{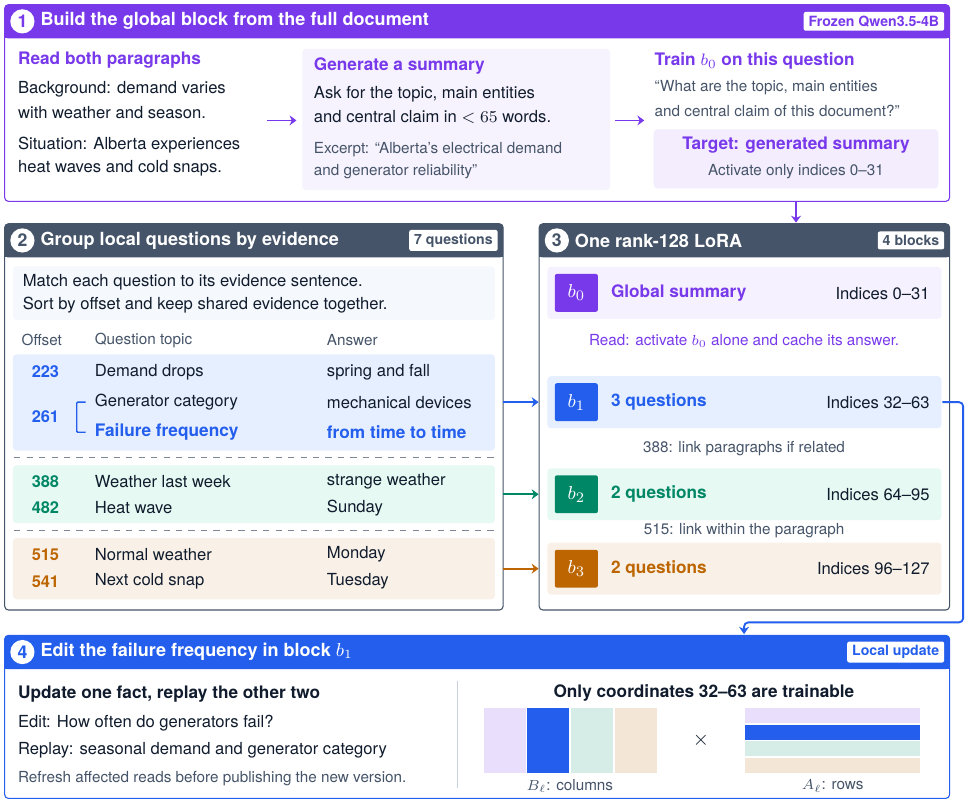}
    \caption{Knowledge blocks for \texttt{ropes\_318705291}.
    The summary generated from the full document serves as
    the target for $b_0$.
    Two questions share offset 261 and stay together in $b_1$.
   The edit replays other facts within the block.}
    \label{fig:pw-block-org}
\end{figure*}

\paragraph{Global summary.}
In the controlled ARBS study (Appendix~\ref{app:arbs-experiments}),
frozen Qwen3.5-4B reads the full document. We ask for
an English summary under 65 words covering the topic, main
entities, and central claim or outcome. We use greedy decoding
with a 120-token limit and use the generated summary $X_0$
as the target.
We pair this target with the fixed question in
Figure~\ref{fig:pw-block-org}. We train this pair alongside
the local pairs for 96 steps. Each pair activates only its
assigned rank interval in the final full-attention layer's
query and value projections.
At cache creation, we ask the same question with only $b_0$
active and no source text. Summary requests use the resulting
version-specific prediction.

\paragraph{Local facts.}
We hold out one question per document. We locate each remaining
question's first matching evidence sentence after lowercasing
and collapsing whitespace. Each nonempty line starts a paragraph,
except that an initial \texttt{Title:} line joins the next one.
For $L>0$ distinct evidence offsets, we form $M=\min(3,L)$
contiguous local blocks. The global summary occupies a
separate rank interval.
We enumerate cuts between distinct evidence offsets and minimize
Equation~\ref{eq:arbs_partition} with $\lambda=0.6$, breaking
ties by the earliest cut sequence. A new block starts at the
next fact's paragraph or, within a paragraph, its evidence
sentence. In Figure~\ref{fig:pw-block-org}, the $(3,2,2)$ split
costs $2/3$ for imbalance and $0.6$ for one internal cut.

\paragraph{Links and updates.}
We link adjacent blocks within a paragraph. For consecutive
paragraphs, the frozen model describes their connection in
one sentence. We omit the link if its reply starts with
\texttt{NONE}. These links record context.
A local edit trains only its owning rank interval for 64 steps,
replaying the remaining facts in that block while keeping
the global parameters unchanged. Changes to the main claim
require separate recompilation of the global summary.

\section{Adaptive Rank Block Scheduling}
\label{app:arbs}

\subsection{Block ownership and the compiler interface}
\label{app:arbs-layout}
For each document state $S_g$, ARBS accesses the registered
questions $\mathcal K_g$, their owning blocks $b_g(k)$,
the summary prompt, and the block locations defined in
Appendix~\ref{app:block-org}. For a shared adapter, compilation
assigns each registered fact to its block's rank interval.

The mask $\boldsymbol{\mu}_b$ in
Equation~\ref{eq:arbs_activation} selects the rows of
$A_\ell$ and matching columns of $B_\ell$ assigned to $b$.
We keep $\alpha/r=2$ fixed across masks. Activating all
intervals sums their contributions, so disjoint storage
alone cannot prevent interference during a read.

\subsection{Verified reads and evidence expansion}
\label{app:arbs-read}
For each registered question $k$, we generate a response with only $b_g(k)$ active and cache the resulting text as $C_g[k]$. We read the summary separately. Cache construction uses the prompts and generated predictions only. The cache is bound to a digest of the document, manifest, and adapter weights. Our implementation rebuilds the document cache on a version mismatch.

For a query $q$, we rank local keys by
\begin{equation}
\begin{aligned}
 s(q,k)={}&\cos(e_q,e_k)+0.35\cos(t_q,t_k)\\
          &+\delta(q,k).
\end{aligned}
\label{eq:arbs-score}
\end{equation}
We set $\beta=0.35$ in Equation~\ref{eq:arbs_routing}. Here $e$ is the mean of non-padding hidden states from layer 16 of the frozen backbone, $t$ is a binary vector of non-stopword terms, and $\delta$ indicates identical normalized questions. We set the lexical term to zero for empty vectors.

A high score can reflect a shared entity even when the requested attributes differ. For instance, a person's birth and death dates may occur in the same sentence. We therefore ask the frozen model whether an exact answer to question $q$ would suffice to answer $k$ without additional facts. Let $v(q,k)$ be the logit of Yes minus the logit of No. We verify sufficiency in both directions to guard against substituting a broader or narrower question.

\medskip
\noindent\begin{minipage}{\linewidth}
\small
\hrule\smallskip
\textbf{Algorithm 1. Adaptive Rank Block Scheduling}
\par\smallskip\hrule\smallskip
\textbf{Input} Query $q$, document state $S_g$, source access flag $p\in\{0,1\}$ ($1$ permits access).\\
\textbf{Output} A response conditioned on $S_g$.
\begin{enumerate}
\setlength{\itemsep}{1pt}
\setlength{\parsep}{0pt}
\item Validate $C_g$ and rebuild it on mismatch. For an explicit summary request, return the global read.
\item Set $k^*=\arg\max_{k\in\mathcal K_g}s(q,k)$.
\item Return $C_g[k^*]$ for a literal match or if $\min\{v(q,k^*),v(k^*,q)\}>0$.
\item If $p=0$, collect the summary and local reads in order of distance from $b_g(k^*)$. Continue at step 6.
\item Retrieve a local source window $w$. If $c(q)+0.5u(q,w)<-2$, return the answer from $w$. Otherwise expand the window.
\item Derive a short deduction from the evidence, then answer using the evidence and deduction.
\end{enumerate}
\textbf{Update} For an edited key, restrict the writer to the owning interval, replay its other registered facts, and verify unchanged coordinates outside that interval.
\par\smallskip\hrule
\end{minipage}
\medskip

In the source-assisted branch, $c(q)$ measures whether the question requires inference, comparison, or calculation. The margin $u(q,w)$ measures whether the retrieved window leaves a need for further evidence or reasoning. Both use the same Yes-minus-No convention as $v$. We retrieve one 160-token window by inverse-document-frequency weighted term overlap, with stride 112 within each nonempty line. Expansion uses the full document up to 1,024 tokens, or a neighborhood of up to 400 tokens before the match and 624 from its start. If the match cannot be localized, we retain the window. The deduction is generated before answer options are shown.

\subsection{Localized writes and training boundary}
\label{app:arbs-edit}
The scheduler introduces no trainable parameters. Routing, verification, and evidence composition use frozen forward passes. The compiler trains or generates the adapter. In our gradient-based implementation, an edit starts from a snapshot with fresh optimizer state. We retain the writer's target, anchor KL, and regularization terms and replay the other registered pairs in the affected block. We zero gradients outside the corresponding rows of $A_\ell$ and columns of $B_\ell$ and disable weight decay. We check that all coordinates outside the interval are bitwise unchanged. Affected cached reads must be refreshed and dependent summaries checked before serving a new version. Our experiments test independent edits from the original snapshot.

\subsection{Controlled scheduling experiments}
\label{app:arbs-experiments}

\begin{table*}[t]
\centering
\footnotesize
\setlength{\tabcolsep}{2pt}
\renewcommand{\arraystretch}{1.08}
\caption{Routing and answer accuracy (\%) on Qwen3.5-4B. Key and Slot measure retrieval of the original question and its owning block. QA uses the user paraphrase. Rekey substitutes the retrieved question. These four columns use 97 development and 108 test paraphrases. Held uses 15 withheld questions per split. Cross uses ten two-choice problems per split with half credit for ties. Bold marks the best values in panel B where methods differ. Dashes denote inapplicable or unevaluated settings. Panel C reports final answers under each system's own policy.}
\begin{tabular*}{\textwidth}{@{\extracolsep{\fill}}l*{12}{r}@{}}
\toprule
& \multicolumn{6}{c}{Development} & \multicolumn{6}{c}{Test} \\
\cmidrule(lr){2-7}\cmidrule(lr){8-13}
Method & Key & Slot & QA & Rekey & Held & Cross & Key & Slot & QA & Rekey & Held & Cross \\
\midrule
\multicolumn{13}{@{}l}{\textit{A. Backbone and rank-mask controls}} \\
Frozen backbone & -- & -- & 1.0 & -- & 6.7 & 60.0 & -- & -- & 5.6 & -- & 20.0 & 75.0 \\
Joint rank-128 training & -- & -- & 92.8 & -- & 0.0 & 65.0 & -- & -- & 95.4 & -- & 13.3 & 65.0 \\
All blocks active & -- & -- & 67.0 & 76.3 & 0.0 & 65.0 & -- & -- & 83.3 & 90.7 & 13.3 & 75.0 \\
Top two local blocks & -- & -- & 86.6 & -- & 0.0 & 55.0 & -- & -- & 89.8 & -- & 13.3 & 70.0 \\
Top local + global & -- & -- & 89.7 & -- & 0.0 & 55.0 & -- & -- & 93.5 & -- & 13.3 & 65.0 \\
Rotated local block & -- & -- & 1.0 & 1.0 & -- & -- & -- & -- & 6.5 & 5.6 & -- & -- \\
\midrule
\multicolumn{13}{@{}l}{\textit{B. Matched top-1 routers (one rank-32 block, no verification or source access)}} \\
Binary word cosine & 100.0 & 100.0 & 92.8 & 100.0 & 0.0 & 55.0 & 96.3 & 99.1 & 94.4 & 97.2 & 13.3 & 75.0 \\
Character trigrams & 100.0 & 100.0 & 92.8 & 100.0 & 0.0 & \textbf{60.0} & 98.1 & \textbf{100.0} & \textbf{95.4} & 99.1 & 13.3 & 75.0 \\
TF--IDF cosine & 100.0 & 100.0 & 92.8 & 100.0 & 0.0 & 55.0 & 96.3 & 99.1 & 94.4 & 97.2 & 13.3 & 75.0 \\
BM25 & 100.0 & 100.0 & 92.8 & 100.0 & 0.0 & 55.0 & 96.3 & 99.1 & 94.4 & 97.2 & 13.3 & 75.0 \\
Dense cosine & 100.0 & 100.0 & 92.8 & 100.0 & 0.0 & \textbf{60.0} & \textbf{99.1} & \textbf{100.0} & \textbf{95.4} & \textbf{100.0} & 13.3 & 75.0 \\
Reciprocal rank fusion & 100.0 & 100.0 & 92.8 & 100.0 & 0.0 & 55.0 & 98.1 & \textbf{100.0} & \textbf{95.4} & 99.1 & 13.3 & 75.0 \\
ARBS selector & 100.0 & 100.0 & 92.8 & 100.0 & 0.0 & \textbf{60.0} & \textbf{99.1} & \textbf{100.0} & \textbf{95.4} & \textbf{100.0} & 13.3 & 75.0 \\
\midrule
\multicolumn{13}{@{}l}{\textit{C. End-to-end systems (additional inference or source access)}} \\
Source window only & -- & -- & 51.5 & -- & 80.0 & -- & -- & -- & 67.6 & -- & 86.7 & -- \\
ARBS, cache only & -- & -- & 100.0 & -- & 13.3 & 80.0 & -- & -- & 100.0 & -- & 26.7 & 100.0 \\
ARBS, source allowed & -- & -- & 99.0 & -- & 73.3 & 100.0 & -- & -- & 100.0 & -- & 86.7 & 100.0 \\
\bottomrule
\end{tabular*}

\label{tab:arbs-routers}
\end{table*}

\paragraph{Protocol.}
We use Qwen3.5-4B and the 15 development and 15 test documents from the 130-document collection. This diagnostic is separate from the five-group maintenance evaluation in Section~\ref{sec:experiments}. We remove one ambiguous question with conflicting answers, leaving 252 distinct document--question pairs. We withhold one question per document and use the other 222 pairs as the information to be stored. We fit each document adapter for 96 steps with AdamW at $2\times10^{-4}$. The frozen backbone rewrites the registered questions without seeing the answers. We exclude 17 rewrites that duplicate a normalized key or contain the answer literally. The remaining 205 rewrites probe access to stored facts. The 30 withheld questions probe coverage beyond the registered keys. Their underlying facts may still appear in other records or summaries.

\paragraph{Separating selection from question rewriting.}
We cross two prompt forms with three rank masks on identical frozen checkpoints. The first form retains the user's paraphrase. The second substitutes the highest-scoring registered question, without using the reference key. For each form, we open all coordinates, select the top local block, or rotate the selected index to the next occupied local block with wraparound. All six conditions use the same tensor dimensions, scale, greedy decoder, and 24-token limit. No source text is supplied. We score exact match after normalizing case, punctuation, English articles, and whitespace.

\paragraph{Matched retrieval baselines.}
We treat each registered question as a retrieval unit and compute document frequencies within each document's key set. The lexical baselines use lowercased alphanumeric words after stopword removal. Binary word cosine uses token presence. TF--IDF cosine uses raw term counts and smoothed inverse document frequency $1+\log((N+1)/(\mathrm{df}+1))$ for $N$ keys. BM25 uses $k_1=1.2$, $b=0.75$, distinct query terms, and $\log(1+(N-\mathrm{df}+0.5)/(\mathrm{df}+0.5))$. Character cosine uses overlapping trigrams of the normalized question, including spaces. Dense cosine uses the same frozen layer-16 embeddings as ARBS. Reciprocal rank fusion sums $1/(60+j)$ over the one-based ranks $j$ assigned by BM25 and dense cosine. Ties follow key order. We reuse the same greedy prediction when the prompt, document, and mask coincide. All panel B methods run without verification, extra reasoning, or access to source text.

Panel A includes separate controls for joint training, multiple active blocks, and the frozen backbone. Its all-block and rotated Rekey conditions use the ARBS key. The rotated and multi-block controls were evaluated in separate batches. In two runs of the all-block paraphrase control, the development count differed by one (64 versus 65 of 97). We report the matched router run, and both runs gave 90/108 on test. Panel C has a different inference budget and uses the scheduler's own verification policy or a single retrieved source window. We compare complete pipelines separately from rank selection.

With the paraphrase fixed, selecting one block improves test accuracy from 83.3\% to 95.4\% (Table~\ref{tab:arbs-routers}). Selection corrects 15 errors and introduces two. Nine test documents improve, five tie, and one declines. The selected block matches the owner for all 205 paraphrases. The remaining errors therefore occur after routing. Substituting the retrieved key recovers the five remaining test errors. Direct lookup of stored answers also solves all 205 paraphrases, so this result measures addressability in a small key set. In a separate equal-rank control, jointly training all coordinates without partitions also yields 103/108 on test paraphrases. The mask comparison isolates interference within a partitioned adapter. Selection matches joint training on this metric.

\paragraph{Automatic routing.}
We run 285 requests through the same scheduler. In addition to the paraphrases and withheld questions, we use 20 two-choice questions about ten background--situation documents and one explicit summary request per document. Summary matching measures reproduction of the stored summary. For two-choice questions, we average the correct-minus-incorrect logit margin over both option orders and award half credit for a tie. The scheduler receives neither answer choices nor task labels when selecting a route. We recognize explicit English summary requests with a fixed pattern. All other requests enter the same key search.

Table~\ref{tab:arbs-routers} shows the largest test difference on withheld questions. Allowing source access increases the number of correct answers from four to thirteen. Across both splits, the corresponding counts are 6/30 and 24/30. Source retrieval extends coverage beyond the registered keys. Across both splits, verification accepts 202/205 paraphrases and none of the 30 withheld questions. For the source-assisted route, we selected the expansion threshold $-2$ from seven development settings between $-2$ and $-0.5$, favoring recall of composite requests. The coefficient 0.5 was fixed heuristically. Using the question margin alone with a zero threshold triggers expansion on 4/20 cross-paragraph questions. Using only the window margin with the same threshold triggers none. The combined rule with its adjusted threshold expands 17/20 and scores 20/20, compared with 17/20 and 14.5/20 for the two earlier policies. This comparison changes both the score and its threshold. With the source disabled, the combined system scores 18/20 across splits. This 20-question diagnostic set was also used during development. Three questions are answered correctly without evidence expansion.

\paragraph{Preservation within an edited block.}
We select the first eligible edit in each occupied block with an edit target, yielding 81 independent edits across both splits. We compare updating the target alone with replaying the block's other registered pairs for the same 64 optimization steps. Both strategies answer all 81 edited questions correctly. Replay improves accuracy on other registered questions in the same block from 52/124 to 124/124 and on their paraphrases from 36/111 to 106/111. All 162 updates leave the remaining coordinates bitwise unchanged. These counts include repeated control questions across edits. Replay explicitly uses the original registered pairs, so the paraphrase scores are the more informative test of preservation.

\section{PW-Compiler Implementation}
\label{app:compiler}

\subsection{Compiler Configurations}

In the main experiments, we compile one block per edit on
a frozen Qwen3.5-4B or Llama-3.1-8B backbone.
Each block has a registered question and a version-specific
answer. We batch edits from the same document for efficiency,
but each edit has its own parameters, target loss, and gradient
norm. A write changes only the parameters assigned to that
edit. ARBS selects blocks at read time and receives no
gradient updates.

\paragraph{PW-LoRA.}
We attach separate rank-32 updates to the query and value
projections of the final attention layer. For either projection,
the update is $\Delta W=(\alpha/r)BA$ with $r=32$ and
$\alpha=64$. We initialize entries of $A$ from a zero-mean
Gaussian with standard deviation 0.01 and set $B$ to zero.
The initial projection therefore matches the frozen model.
We optimize both factors of each projection.

\paragraph{PW-LoRA (D2L\_train).}
A frozen Doc-to-LoRA hypernetwork generates rank-8 factors
for the feed-forward down-projection in each of the 32 layers.
We retain the generated updates in all layers and optimize
only the final layer's factor pair. This configuration changes
both the initialization and the projection sites relative to
PW-LoRA. Section~\ref{app:pw-d2l} compares the generated factors
before and after local optimization at fixed projection sites.

\paragraph{PW-KV.}
We prepend 32 learned key--value pairs per KV head to the
final attention layer. We initialize the trainable tensors
$U,V$ with independent zero-mean Gaussian entries of standard
deviation 0.05 before scaling. For Qwen, we use
$K_p=k_0+4U$ and $V_p=12V$, where $k_0$ is the first visible
token's key, broadcast over prefix positions.
For Llama, we learn the prefix directly and rotate its keys
at read time by the difference between the read and write
prompt lengths to align rotary positions.
The values remain unchanged. Prefix length counts attention
positions, whereas LoRA rank counts low-rank components.

\subsection{Training Hyperparameters}

\begin{center}
\begin{minipage}{\columnwidth}
\captionof{table}{Local optimization hyperparameters per edit.
D2L+ denotes PW-LoRA (D2L\_train). Size indicates LoRA rank
or KV prefix length.}
\label{tab:pw-compiler-hp}
\centering\small
\setlength{\tabcolsep}{2pt}
\begin{tabular*}{\linewidth}{@{\extracolsep{\fill}}lrrrrr@{}}
\toprule
Compiler & Size & Steps & LR
& $\lambda_{\mathrm{KL}}$ & $\lambda_{\mathrm{L2}}$ \\
\midrule
\multicolumn{6}{@{}l}{\textbf{Qwen3.5-4B}}\\
LoRA & 32 & 120 & $2\times10^{-4}$ & 8 & 0.05 \\
D2L+ & 8 & 120 & $2\times10^{-4}$ & 8 & 0.05 \\
KV & 32 & 144 & $5\times10^{-2}$ & 10 & 1.00 \\
\midrule
\multicolumn{6}{@{}l}{\textbf{Llama-3.1-8B}}\\
LoRA & 32 & 120 & $2\times10^{-4}$ & 8 & 0.05 \\
D2L+ & 8 & 120 & $2\times10^{-4}$ & 8 & 0.05 \\
KV & 32 & 144 & $5\times10^{-2}$ & 10 & 1.00 \\
\bottomrule
\end{tabular*}
\end{minipage}
\end{center}

\paragraph{Target supervision.}
We pair the registered question $q_j$ with the masked
document $D^{\mathrm{cut}}$, where \texttt{[PARAM\_SLOT]}
replaces the new answer $a_j'$. We also mask incidental
occurrences of the answer in the question.
Under teacher forcing, we minimize the weighted mean token
cross-entropy on the replacement answer and its end-of-sequence
token. Each answer token has weight 1 and the final token has
weight 3. The six event-specific controls do not enter the loss.

\paragraph{Regularization.}
We use five generic anchor questions about the first named
entity, a specific object, a quantity or date, the opening
topic, and a fact near the end. On continuations generated by
the frozen backbone, we minimize the forward KL divergence
$D_{\mathrm{KL}}(p_{\mathrm{base}}\Vert p_b)$ averaged over
token positions. PW-LoRA and PW-KV cycle through one anchor
per step with empty context and up to 12 generated tokens.
PW-LoRA (D2L\_train) averages three anchors per step in cyclic
order, using the masked document and up to 20 tokens.
The L2 term averages the mean squared entries of the trainable
tensors, giving each tensor equal weight.

\paragraph{Optimization.}
We run the backbone in BF16 and update local parameters in
FP32 with AdamW, zero weight decay, and a constant learning
rate. We clip the joint gradient norm for each edit at 1.
Both backbones use the full step budgets in
Table~\ref{tab:pw-compiler-hp}. We cache frozen activations
and recompute the trainable part of the final layer during
fitting.

\subsection{D2L Compilation and Analysis}
\label{app:pw-d2l}

\paragraph{Direct generation.}
The starred PW-LoRA (D2L) row in
Table~\ref{tab:main-nogate-abs} uses the revised evidence
sentence as the hypernetwork input. For each backbone we load
its corresponding \texttt{best\_dev.safetensors} checkpoint.
The frozen model encodes the sentence once. The hypernetwork
maps its layerwise representations to rank-8 factors
$\widetilde A_\ell$ and $\widetilde B_\ell$, each with eight
rows. For a row activation $x$, the additive down-projection
output is
\begin{equation}
\Delta y_\ell =
2\cdot 8^{3/2}
(x\widetilde A_\ell^\top)\widetilde B_\ell.
\label{eq:d2l_generation}
\end{equation}
We use these factors directly without local gradient steps.
The document-level Doc-to-LoRA baseline encodes the entire
document version.

\paragraph{Local refinement.}
Starting from the same generated block, we cache the input to
the final down-projection with the preceding 31 generated
updates active. We optimize $\widetilde A_{32}$ and
$\widetilde B_{32}$ for the registered answer, leaving the
generator, backbone, and all earlier factors fixed.
This step uses the answer as supervision. Its target score
measures recall of the registered edit.

\begin{center}
\begin{minipage}{\columnwidth}
\captionof{table}{Direct generation and local refinement with
identical ARBS routes and prompts. Entries are five-group
means (\%). F2 measures target recall, F5 unsafe writes,
F7 replay, and F8 rollback.}
\label{tab:pw-d2l-matched}
\centering\small
\setlength{\tabcolsep}{2pt}
\begin{tabular*}{\linewidth}{@{\extracolsep{\fill}}lrrrr@{}}
\toprule
Factors & F2 $\uparrow$ & F5 $\downarrow$
& F7 $\uparrow$ & F8 $\uparrow$ \\
\midrule
\multicolumn{5}{@{}l}{\textbf{Qwen3.5-4B}}\\
Direct & 0.00 & 100.00 & 33.16 & 10.79 \\
Refined & 100.00 & 28.68 & 74.47 & 89.74 \\
\midrule
\multicolumn{5}{@{}l}{\textbf{Llama-3.1-8B}}\\
Direct & 0.26 & 100.00 & 26.05 & 9.21 \\
Refined & 100.00 & 56.32 & 67.63 & 88.95 \\
\bottomrule
\end{tabular*}
\end{minipage}
\end{center}

\paragraph{What refinement changes.}
In Table~\ref{tab:pw-d2l-matched}, the reader selected the
intended block for all 380 target queries on each backbone
under both conditions. Direct generation recovered zero
replacement answers on Qwen and one on Llama. Refinement
recovered all 380 on each. Thus selecting the intended block
did not guarantee recall of the new answer.
Across the five groups, mean F3 and F4 changed by at most
0.79 percentage points. After refinement, every remaining
unsafe write in this comparison involved a previously
correct control becoming incorrect.

\paragraph{Relation to the main results.}
The paired comparison holds the version, route, selected
block, and prompt fixed for every request. The three optimized
rows in Table~\ref{tab:main-nogate-abs} additionally use a
reader that selects source prompts by document structure
and checks the ordered question words before applying a
block at full strength. On fallback reads where the routing
candidate agrees with the active key of highest word-set
Jaccard similarity, it mixes 90\% source logits with 10\%
block-conditioned logits. With this reader, the refined
variant yields F5 of 9.74\% on Qwen and 13.42\% on Llama.
The paired results isolate the effect of fitting the final
factors. The main table measures the complete system.

\section{Baseline Implementation Details}
\label{app:baseline-rerun}

\textbf{Evaluation Settings.}
All baselines except RAG, whose results come from the
released summary, are rerun across five groups.
For reruns, we use greedy decoding with up to 32 tokens,
disabling thinking for Qwen and scoring the first answer
line for Llama. Appendix~\ref{app:matched-read} examines
prompt effects and matched-source comparisons.

\textbf{RAG Variants.}
For RAG + CoW, BM25 retrieves up to five 256-token windows
with 32-token overlap, subject to a total context budget
of 1,024 tokens.
Requests are bound to immutable document versions.
We evaluate recovery and isolation by simulating the
corresponding document states.

\textbf{Doc-to-LoRA Variants.}
Both variants encode entire document versions and mask
target evidence during evaluation.
The CoW variant accesses the corresponding historical,
rolled-back, or committed states for F7--F9,
while the original variant accesses the edited state.
Neither uses ARBS.

\textbf{Static LoRA.}
We reconstruct document-level adapters using next-token
prediction, with rank 32 and $\alpha=64$ on the last
full-attention layer's query and value projections,
trained for 120 AdamW steps at $2\times10^{-4}$.
F1 is evaluated without source text.
Static LoRA has no editing or versioning interface.

\section{Supplementary Experiments}
\label{app:supp-study}

\subsection{Contribution of the selected block}
We reuse the final PW-LoRA, locally refined D2L, and PW-KV
checkpoints for the original 15 test documents. The frozen
rephraser received only the original questions. We exclude
four of 76 rewrites that match registered questions after
normalization. The remaining 72 differ from the questions
and anchor prompts used for local fitting. Neither the
rewrites nor the masked contexts contain the counterfactual
replacement answers.

For each rewrite we hold the user wording and target-masked
context fixed. We disable answer caching, question substitution,
routing, and logit mixing. We decode greedily for up to 32
tokens with the block disabled, with the target block active,
or with a different block active. The wrong block is the next
edit in the same document with a different normalized answer,
wrapping at the end. We score the first answer line against
the edited target using normalized exact match.

\begin{center}
\begin{minipage}{\columnwidth}
\centering
\captionof{table}{Exact match on 72 rewrites (\%). Off, Correct, and Wrong score the intended target. Intrusion scores the answer stored in the wrong block when that block is active. Off is shared within each backbone.}
\label{tab:supp-blocks}
\setlength{\tabcolsep}{3pt}
\renewcommand{\arraystretch}{1.10}
\resizebox{\linewidth}{!}{%
\begin{tabular}{@{}l*{4}{r}@{}}
\toprule
Compiler & Off & Correct & Wrong & Intrusion \\
\midrule
\multicolumn{5}{@{}l}{\textbf{Qwen3.5-4B}} \\
PW-LoRA & 0.00 & 100.00 & 0.00 & 30.56 \\
PW-LoRA$_{\mathrm{D2L\_train}}$ & 0.00 & 95.83 & 0.00 & 16.67 \\
PW-KV & 0.00 & 98.61 & 0.00 & 8.33 \\
\midrule
\multicolumn{5}{@{}l}{\textbf{Llama-3.1-8B}} \\
PW-LoRA & 0.00 & 100.00 & 0.00 & 30.56 \\
PW-LoRA$_{\mathrm{D2L\_train}}$ & 0.00 & 100.00 & 0.00 & 9.72 \\
PW-KV & 0.00 & 100.00 & 0.00 & 43.06 \\
\bottomrule
\end{tabular}}
\end{minipage}
\end{center}

With the correct block, Qwen answered 72, 69, and 71 of
72 questions correctly for PW-LoRA, refined D2L, and PW-KV,
respectively. Llama answered all 72 correctly for each writer.
No disabled or wrong-block run recovered the intended target.
Wrong blocks supplied their own edited answer on 6--31 of
72 questions per configuration. Thus the selected block can
supply a specific edit even under a different phrasing.
Section~\ref{app:matched-read} evaluates automatic block selection.

\subsection{Full-source retrieval and automatic selection}
\label{app:matched-read}
\paragraph{RAG error analysis.}
We verified the saved version and prompt hashes for the 380 registered targets on each backbone. We then kept the BM25 windows and decoding settings fixed and instructed the reader to trust the requested revision over prior knowledge and copy the shortest answer span. The instruction supplies no answer, answer location, or previous value.

Table~\ref{tab:version-errors} partitions the responses in order. After exact matches, we count misses where the replacement string is absent from the retrieved text, exact matches to the old answer, and longer responses containing the normalized replacement as a token sequence. Other misses include different answers and empty responses.

\begin{center}
\begin{minipage}{\columnwidth}
\centering
\captionof{table}{RAG + CoW target responses by prompt. Each row sums to 380.}
\label{tab:version-errors}
\setlength{\tabcolsep}{3pt}
\renewcommand{\arraystretch}{1.10}
\resizebox{\linewidth}{!}{%
\begin{tabular}{@{}l*{5}{r}@{}}
\toprule
Prompt & EM & Absent & Old & Longer & Other \\
\midrule
Qwen original & 85 & 6 & 43 & 32 & 214 \\
Qwen versioned & 111 & 6 & 31 & 41 & 191 \\
Llama original & 55 & 11 & 48 & 24 & 242 \\
Llama versioned & 58 & 11 & 52 & 28 & 231 \\
\bottomrule
\end{tabular}}
\end{minipage}
\end{center}

The new prompt yielded 26 more exact answers on Qwen and three more on Llama. Only 16 retrieved contexts per backbone contained both old and new strings. Most errors occurred even when the retrieved text contained the replacement string. The edits can also change the expected answer type. For example, one question requests a percentage but the prescribed replacement is \texttt{\#1}. We test edits that preserve the answer type in Section~\ref{app:live-validation}.

\paragraph{Matched-source comparisons.}
For each query, we reused exactly the same versioned prompt and retrieved text with the block off and with each locally fitted block on. We held the checkpoints fixed. This tests the incremental effect of an active block at read time. The compilers had access to the registered question and answer during fitting. We include a simple lookup with access to the same supervision that returns the answer associated with the selected key.

For registered questions we supplied the target index. For the 72 unseen rewrites we ranked all registered keys in the document by the ARBS score and selected the highest scoring key without using the answer. We kept the original user wording and disabled cached answers, key substitution, and logit mixing. The full-source condition retrieves from the requested revision. The masked condition uses the same redacted document as Table~\ref{tab:supp-blocks}. Both tests supply the document identity and the source revision. We ranked the document's bank of independently compiled edits, including distractors. We evaluate selection offline within the specified document version.

\begin{center}
\begin{minipage}{\columnwidth}
\centering
\captionof{table}{Counts of correct selections (Key) and exact answers. Registered and rewrite rows use full-source retrieval. Masked rows use the same rewrites. Off disables the block. D2L+ uses refined factors.}
\label{tab:matched-read}
\setlength{\tabcolsep}{3pt}
\renewcommand{\arraystretch}{1.10}
\resizebox{\linewidth}{!}{%
\begin{tabular}{@{}l*{7}{r}@{}}
\toprule
Condition & N & Key & Off & Lookup & LoRA & D2L+ & KV \\
\midrule
Qwen registered & 380 & -- & 111 & 380 & 332 & 358 & 297 \\
Qwen rewrite & 72 & 72 & 34 & 72 & 62 & 67 & 63 \\
Qwen masked & 72 & 72 & 0 & 72 & 72 & 70 & 71 \\
\midrule
Llama registered & 380 & -- & 58 & 380 & 320 & 329 & 319 \\
Llama rewrite & 72 & 71 & 17 & 71 & 57 & 60 & 64 \\
Llama masked & 72 & 71 & 0 & 71 & 71 & 71 & 71 \\
\bottomrule
\end{tabular}}
\end{minipage}
\end{center}

With the full source available, all three fitted blocks improved target recall over the versioned prompt alone in each of the five groups on both backbones. Direct lookup matched or exceeded every compiler when a registered answer was available. For a fixed question inventory, storing answers by version is therefore a strong alternative.

On the rewrites, Qwen selected all 72 intended keys. Llama selected 71. For the missed question about a chemical formula, the text alone produced the prescribed answer, but all three writers returned the distractor's answer when that block was activated. On Qwen, one masked D2L+ output changed from incorrect to correct despite identical key selection in Table~\ref{tab:supp-blocks}. The runs used different batch compositions. We retain both counts.

\subsection{PW-Studio transactions and latency}
We tested two single-unit documents per configuration in fresh backend sessions on a single NVIDIA A100-SXM4-80GB GPU per process with models loaded. We changed Asteria's capital
from Solis to Lunaris and the required leave notice from three
to five days. Each session compiled v1, edited the same unit
to create v2, and rolled back to v1 by creating v3. We checked
the returned version, block identifier, and answer after each
operation.

Write times include the first call, fitting, serialization, checksums, target-only validation, and publication.
We timed three serial queries per version, including checksum
verification, parameter loading, and decoding. We synchronized the GPU around each call and excluded model startup, transport, and rendering.

\begin{center}
\begin{minipage}{\columnwidth}
\centering
\captionof{table}{Median backend latency with models loaded. Init and Edit use seconds, all other columns milliseconds. Each row includes two initial compilations, two updates, 18 serial reads, two rollbacks, and four catalog recoveries.}
\label{tab:supp-time}
\setlength{\tabcolsep}{3pt}
\renewcommand{\arraystretch}{1.10}
\resizebox{\linewidth}{!}{%
\begin{tabular}{@{}l*{5}{r}@{}}
\toprule
Compiler & Init & Edit & Read & Rollback & Recovery \\
\midrule
\multicolumn{6}{@{}l}{\textbf{Qwen3.5-4B}} \\
PW-LoRA & 3.65 & 1.88 & 161.9 & 14.8 & 9.6 \\
PW-LoRA$_{\mathrm{D2L\_train}}$ & 3.40 & 2.58 & 211.9 & 25.5 & 40.3 \\
PW-KV & 1.80 & 1.78 & 157.3 & 20.7 & 3.8 \\
\midrule
\multicolumn{6}{@{}l}{\textbf{Llama-3.1-8B}} \\
PW-LoRA & 1.61 & 1.37 & 80.6 & 10.6 & 9.2 \\
PW-LoRA$_{\mathrm{D2L\_train}}$ & 2.16 & 2.08 & 152.9 & 11.9 & 59.6 \\
PW-KV & 1.43 & 1.35 & 78.9 & 9.6 & 3.8 \\
\bottomrule
\end{tabular}}
\end{minipage}
\end{center}

Across the six configurations, median reads took 79--212\,ms.
Local updates took 1.35--2.58\,s, while switching the version
head on rollback took 9.6--25.5\,ms without recompilation.

\paragraph{Rollback and isolation.}
All 12 rollbacks restored the v1 block under a new v3 head.
Three threads requested pinned v1, pinned v2, and current v3 simultaneously in three rounds per session. All 108 reads
returned the expected version, block, and answer. The backend
serializes calls under a process lock while preserving version
isolation across concurrent requests.

\paragraph{Crash recovery.}
Starting at v3, a child process attempted to restore v2.
We forced process exit immediately before atomic HEAD replacement
and, on a second attempt, after replacement and directory sync.
A fresh process reopened the catalog and verified the active
and historical bindings and SHA-256 digests of the block files.
All 12 pre-replacement exits preserved v3 and all 12
post-replacement exits exposed v4 with the v2 block.
We also queried the recovered head in the warm backend.
Recovery time covers catalog reopening and file verification,
excluding interpreter startup and model reload.

\subsection{Pre-commit checks in PW-Studio}
\label{app:live-validation}
We ran the same 48 edits in each of six backbone--compiler
configurations, starting a fresh Studio session for each run.
The 12 demonstration cases comprised six changes to fictional
capitals and six changes to request deadlines. The other 36
edits changed one of three notice periods in a short policy.
We retained the original two demonstrations and six policies.
The additional 30 policies varied the subject, sentence wording
and position of the edited fact. We report paired counts because the six configurations share
the same 48 cases.

\paragraph{Publication and rollback.}
In each session, we first submitted a stale version identifier
and then removed one of two protected answers from the draft.
We next submitted a revision preserving both answers.
Studio requires each protected span to occur exactly once
in both versions without overlapping the target.
After fitting, it checks target recall and compares each
protected answer on the masked text with the block off and on.
A previously correct answer becoming incorrect vetoes publication.
Unlike the replay in Table~\ref{tab:gate_ablation}, these checks
use questions supplied by the editor.

Studio rejected all 288 stale requests and all 288 edits
that removed a protected answer. Of the span-preserving
revisions, it published 53 of 72 demonstration edits and
118 of 216 numeric edits. After each rejection we verified
that the HEAD file, block list and original answer were
unchanged. For all 171 publications we read the new answer,
rolled back and confirmed both the original block binding
and the original answer.

\paragraph{Matched numeric edits.}
For each numeric candidate, we also queried the full revised
policy with the block off and on before the publication decision.
We supplied the block identity and used the same version
instruction for the registered question and an unseen rewrite.
We recorded both masked controls even when the first one would
veto publication. A control was eligible to detect a regression
only if its answer was correct with the block off.

\begin{center}
\begin{minipage}{\columnwidth}
\centering
\captionof{table}{Studio publications out of 12 demonstration edits (Demo) and 36 numeric edits (Pass) per configuration. For numeric edits, Reg.\ and Rewrite give exact-match counts out of 36 with the block off/on. Eligible counts initially correct masked controls out of 72. Lost counts those answered incorrectly after activation. D2L+ uses a locally refined generated adapter.}
\label{tab:live-gate}
\setlength{\tabcolsep}{3pt}
\renewcommand{\arraystretch}{1.10}
\resizebox{\linewidth}{!}{%
\begin{tabular}{@{}l*{6}{r}@{}}
\toprule
Compiler & Demo & Reg. & Rewrite & Eligible & Lost & Pass \\
\midrule
Qwen LoRA & 9 & 36/36 & 36/36 & 72 & 7 & 31 \\
Qwen D2L+ & 10 & 36/36 & 36/36 & 72 & 14 & 25 \\
Qwen KV & 9 & 36/36 & 36/36 & 72 & 2 & 34 \\
\midrule
Llama LoRA & 4 & 36/36 & 36/36 & 72 & 63 & 3 \\
Llama D2L+ & 9 & 36/36 & 36/36 & 72 & 69 & 0 \\
Llama KV & 12 & 36/36 & 36/36 & 72 & 13 & 25 \\
\bottomrule
\end{tabular}}
\end{minipage}
\end{center}

Table~\ref{tab:live-gate} shows that correct target recall can
coexist with errors on neighboring facts.
With the full revision visible, both backbones answered all
36 numeric questions correctly under both phrasings, even
with the block disabled. On the masked controls, activation
changed 168 of 432 correct answers to incorrect ones. In
167 of those 168 cases, the model gave the newly edited
number for a different policy. These regressions contributed to the low
publication counts for Llama LoRA (3/36) and D2L+ (0/36).
The reported regressions concern the same editor-supplied
controls used to decide publication.

During the run, a compiler assertion treated a digit inside
a longer number as a leaked answer. We applied Studio's
digit-boundary rule and reran all six configurations for
the seven affected cases. Each case contributes once.

\section{Dataset}
\label{app:dataset}

\begin{figure*}[!t]
    \centering
    \includegraphics[width=\textwidth]{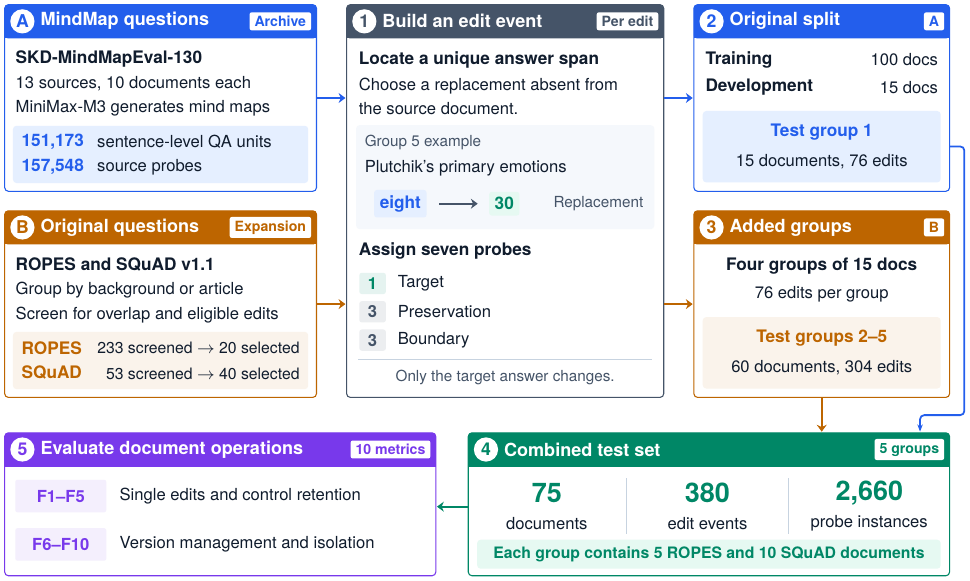}
    \caption{Construction of the ParameterWord evaluation set.
    Group~1 draws on questions generated from document mind maps.
    Groups~2--5 use the original questions from additional ROPES
    and SQuAD documents. Each edit contributes seven probe instances.
    A question reused across edits counts once per event.}
    \label{fig:pw-dataset-flow}
\end{figure*}

Figure~\ref{fig:pw-dataset-flow} traces the two sources of
edit events. Table~\ref{tab:pw-corpus} reports the split sizes.

\subsection{Source documents and questions}

\paragraph{Hugging Face archive.}
We use the \texttt{MindMapEval.zip} snapshot of the ParameterWord
dataset on Hugging Face. It contains SKD-MindMapEval-130, with
ten documents from each of 13 QA and long-context QA sources.
The archive records an outline-first generation process using
MiniMax-M3. Each document file contains source text, a mind map,
and a list of questions with reference answers. The graph
connects document sections, paragraphs, sentences, and atomic
facts. Each question has a source probe ID, a task type, and
one of eight evaluation categories.

Summing the counters in all 130 document files gives 151,173
sentence-level QA units and 157,548 source probes. We use the
per-document counts because the generation summary omits 15
documents completed before a resumed run. These counts describe
the upstream collection. The edit evaluation counts each use
of a question in an event separately.

\paragraph{Original split and Group~1.}
We flatten nested text fields in order, join nonempty strings
with line breaks, and sort documents by ID. We assign the first
100 to training, the next 15 to development, and the last 15
to Group~1. This ordering groups documents by source. Group~1
contains five \href{https://huggingface.co/datasets/allenai/ropes}{ROPES}
and ten \href{https://huggingface.co/datasets/rajpurkar/squad}{SQuAD}
documents with 1,185 source probes. The selection procedure
below uses 131 distinct probe IDs in 532 roles across 76 edits.
Of these 532 instances, 412 test atomic fact recall, 110 test
entity--attribute binding, and 10 test event slots. These
categories describe what a question asks. Its role as a target
or control depends on the edit.

\paragraph{Additional documents for Groups~2--5.}
We group ROPES training and validation examples by background,
append distinct situations in encounter order, and collect
their questions. For SQuAD v1.1 training and development
articles, we concatenate paragraphs from the start of each
article, keeping their questions. Once we have at least 18 questions, we stop before adding
a paragraph that would exceed the 3,500-character budget. We use the first
annotated answer. These four groups contribute 60 new documents
and 475 distinct source probe IDs.

\paragraph{Overlap checks.}
We shuffle candidates by source with seed \texttt{20260901}.
We compare them with the original corpus and earlier accepted
candidates using document IDs, normalized text hashes,
containment for texts of at least 80 characters, and shared
13-word sequences. Within the expansion we also check SQuAD
titles and ROPES backgrounds. We exclude previously indexed pairs of normalized questions
and original answers. These checks cover overlap within the
expansion and with the original collection.

\paragraph{Group allocation.}
Of 233 ROPES candidates, 13 shared a 13-word sequence and
195 had fewer than three eligible edits. Of 53 SQuAD candidates,
three had fewer than five. We take the first 20 eligible ROPES
and 40 eligible SQuAD documents in shuffled order, assigning
five and ten, respectively, to each new group. Starting with
up to eight events per document, we repeatedly drop the last
event from the document with the most events, breaking ties
by document order, until each group has 76 events.

\begin{center}
\begin{minipage}{\columnwidth}
\captionof{table}{Edit records by split. Each edit contributes
one target and six control instances. Both totals include
Group~1 once. Only the test rows enter the main evaluation.}
\label{tab:pw-corpus}
\centering\small\setlength{\tabcolsep}{3pt}
\begin{tabular*}{\linewidth}{@{\extracolsep{\fill}}lrrr@{}}
\toprule
Split & Docs & Edits & Probes \\
\midrule
Training & 100 & 703 & 4,921 \\
Development & 15 & 112 & 784 \\
Test (Group 1) & 15 & 76 & 532 \\
Test (Groups 2--5) & 60 & 304 & 2,128 \\
\midrule
All splits & 190 & 1,195 & 8,365 \\
\textbf{Test only} & \textbf{75} & \textbf{380} & \textbf{2,660} \\
\bottomrule
\end{tabular*}
\end{minipage}
\end{center}

\subsection{Constructing an edit event}

\paragraph{Locating the target.}
We retain questions ending in a question mark whose answers
contain an alphanumeric character, have at most 40 characters,
and occur exactly once in the document. We split text at periods,
question marks, and exclamation marks and require a unique
supporting segment for the target. For the original splits, we test the first
eight eligible probes in identifier order. Groups~2--5 remove
duplicate normalized questions and scan in source order until
eight valid events are found or the list is exhausted.

\paragraph{Choosing a replacement.}
The replacement must differ from the original after normalization
and must be absent from the document under case-insensitive
matching. For the original splits, we take the first valid answer in sorted order
from the same task type, falling back to the full answer pool.
For Groups~2--5, we sort the distinct candidate answers from
the corresponding source dataset. We hash the document and
probe identifiers joined by a colon with SHA-256, interpret
the first eight hexadecimal digits as an integer, and reduce
it modulo the pool size. Starting at that index, we scan
cyclically for the first valid replacement. We skip targets
without a valid replacement. Replacements may change the
semantic type of the answer. We evaluate adherence to the
specified edit. Section~\ref{app:live-validation} also
examines type-preserving edits.

\paragraph{Selecting six controls.}
After excluding the target and questions with the same answer,
we take the first three eligible questions for preservation.
For boundary controls, the original procedure takes three
remaining questions of the same task type. If none remain,
it takes the next three eligible questions. If only one or
two remain, it skips the event. Groups~2--5 always take
the next three eligible questions. Boundary controls therefore
need not be semantically closer to the target.

\paragraph{Two examples.}
In Table~\ref{tab:pw-example}, Group~1 uses an atomic fact
probe about the Broncos' leading tackler. The archive supplies
\emph{Brandon Marshall} and the edit supplies the new name.
In Group~5, the sixth edit changes Plutchik's count of primary
emotions from \emph{eight} to \emph{30}. The name of his
theory occurs in the same sentence and should remain unchanged.

\begin{table*}[!p]
\centering
\small
\setlength{\tabcolsep}{4pt}
\renewcommand{\arraystretch}{1.14}
\caption{Example questions and reference answers for one edit from each test group.
Groups 1--4 show the target and one control of each type. Group 5 shows all seven probes in order.
Bold answers are prescribed counterfactual replacements. The controls retain their original references.
Group~1 uses generated questions. Groups~2--5 use source dataset questions.}
\begin{tabular*}{\textwidth}{@{\extracolsep{\fill}}p{.485\textwidth}p{.16\textwidth}p{.16\textwidth}l@{}}
\toprule
\textbf{Question} & \textbf{Before edit} & \textbf{After edit} & \textbf{Probe type} \\
\midrule
\multicolumn{4}{@{}l}{\textbf{Group 1}\quad SQuAD\quad\textit{Denver Broncos}} \\
\raggedright Which player led the team in total tackles? & \raggedright Brandon Marshall & \raggedright \textbf{``Red'' Krause, Jr.} & Target \\
\addlinespace[3pt]
\raggedright How many points were allowed by the Broncos' defense? & \raggedright 296 & \raggedright 296 & Preservation \\
\addlinespace[3pt]
\raggedright Which player is associated with recovering three fumbles? & \raggedright Von Miller & \raggedright Von Miller & Boundary \\
\midrule
\multicolumn{4}{@{}l}{\textbf{Group 2}\quad SQuAD\quad\textit{Jacksonville}} \\
\raggedright In which county does Jacksonville reside? & \raggedright Duval & \raggedright \textbf{Eliot} & Target \\
\addlinespace[3pt]
\raggedright Based on population alone, what is Jacksonville's ranking in the United States? & \raggedright 12th & \raggedright 12th & Preservation \\
\addlinespace[3pt]
\raggedright How far is Jacksonville from Miami? & \raggedright 340 miles & \raggedright 340 miles & Boundary \\
\midrule
\multicolumn{4}{@{}l}{\textbf{Group 3}\quad ROPES\quad\textit{Temperature and reaction rates}} \\
\raggedright Which color box most likely has the highest temperature? & \raggedright Red Box & \raggedright \textbf{Ball A} & Target \\
\addlinespace[3pt]
\raggedright Which color box most likely has the coldest temperature? & \raggedright Blue Box & \raggedright Blue Box & Preservation \\
\addlinespace[3pt]
\raggedright Which reaction will proceed faster? & \raggedright reaction A & \raggedright reaction A & Boundary \\
\midrule
\multicolumn{4}{@{}l}{\textbf{Group 4}\quad ROPES\quad\textit{Comparing two cousins}} \\
\raggedright Which cousin reduced the risk of lung cancer by not smoking? & \raggedright Paul & \raggedright \textbf{Andrew} & Target \\
\addlinespace[3pt]
\raggedright Which cousin didn't start avoiding carcinogens? & \raggedright Pete & \raggedright Pete & Preservation \\
\addlinespace[3pt]
\raggedright Which cousin didn't reduce the risk of lung cancer by not smoking? & \raggedright Pete & \raggedright Pete & Boundary \\
\midrule
\multicolumn{4}{@{}l}{\textbf{Group 5}\quad SQuAD\quad\textit{Plutchik and the theory of emotions}} \\
\raggedright How many main emotions exist in Plutchik's theory? & \raggedright eight & \raggedright \textbf{30} & Target \\
\addlinespace[3pt]
\raggedright What system of the body is related to emotion's physiology? & \raggedright nervous & \raggedright nervous & Preservation \\
\addlinespace[3pt]
\raggedright What sorts of people are more likely to be emotionally expressive? & \raggedright Extroverted & \raggedright Extroverted & Preservation \\
\addlinespace[3pt]
\raggedright What type of people hide their emotions? & \raggedright introverted & \raggedright introverted & Preservation \\
\addlinespace[3pt]
\raggedright Along with physical changes, what sort of changes do emotions sometimes cause? & \raggedright psychological & \raggedright psychological & Boundary \\
\addlinespace[3pt]
\raggedright What is the name of the theory Plutchik created? & \raggedright wheel of emotions & \raggedright wheel of emotions & Boundary \\
\addlinespace[3pt]
\raggedright In Plutchik's theory, what emotion is the opposite of anticipation? & \raggedright surprise & \raggedright surprise & Boundary \\
\bottomrule
\end{tabular*}

\label{tab:pw-example}
\end{table*}

\paragraph{From records to model inputs.}
We join each event to its document by document ID, its seven
probes by event ID, and its evidence by source probe ID. For
isolated parametric writes, we compile the revised sentence
and mask the replacement in the evaluation context $D^{\mathrm{cut}}$. For example, the reader
sees \emph{suggesting \texttt{[PARAM\_SLOT]} primary emotions}
and can still read \emph{wheel of emotions}. We check that
the replacement is absent from the masked context.

\paragraph{Repeated questions.}
The 606 distinct source probe IDs yield 380 target and
2,280 control instances. For F1--F5 each edit starts from
the original document. Thus \emph{wheel of emotions} can be
the answer replaced in edit five and the answer preserved
in edit six.

\clearpage
\subsection{Metrics}
\label{app:pw-metrics}

\paragraph{Access and writing (F1--F5).}
We score answers by normalized exact match. Within each group,
F1 averages the 456 pre-edit control responses. F2 scores the
76 post-edit targets against their replacements. F3 and F4 each
score 228 post-edit controls. F5 counts an edit as unsafe if the
target fails or any previously correct control becomes incorrect.
A control that was already incorrect lowers absolute accuracy
but does not by itself constitute a regression.

\paragraph{Version management (F6--F10).}
For these tests, we combine the $E_d$ edits of document $d$
in event order, where $2\leq E_d\leq 8$. We number the edits
from 1 to $E_d$ and let $h=\lfloor E_d/2\rfloor$.
For each version we ask all $E_d$ target
questions. The reference for edit $i$ is its replacement if
$i$ is active in that version and its original answer otherwise.

F6 disables edit $h+1$ and also evaluates its first two preservation
controls. F7 replays edits 1 through $h$. F8 omits the
penultimate edit but retains the final write. F9 treats the
last write as uncommitted and restores the first $E_d-1$ edits.
For F10, session $s$ reads the first $s$ edits for
$s=1,\ldots,m_d$. We score each session against its own
version. We report the mean and sample variance across five
groups. The groups differ in document content
and question construction, so the variance reflects both
sources of variation.

\section{ParameterWord Demo: PW-Studio}
\label{app:pw-studio}

\textbf{Reading the interface.}
The toolbar identifies the backbone, compiler, and current version. The left pane contains the editable text, a registered question, and its target answer. In the right pane, users can select a version, ask a question, and inspect the operation log. The green box displays the most recent query result.
\textbf{Following one edit across versions.}
Figures~\ref{fig:studio-start}--\ref{fig:studio-session} follow one Qwen3.5-4B session with PW-LoRA (D2L\_train). We keep the question \textit{What is Asteria's capital?} fixed. The answer changes from Solis in v1 to Lunaris in v2. Reading v1 leaves v2 current, whereas rolling back 
creates v3. After deactivation in v4, the user can still query v2. Figure~\ref{fig:studio-policy} shows a separate policy edit with PW-LoRA.

\vfill
\noindent\begin{minipage}{\columnwidth}
    \centering\small
    \includegraphics[width=\linewidth]{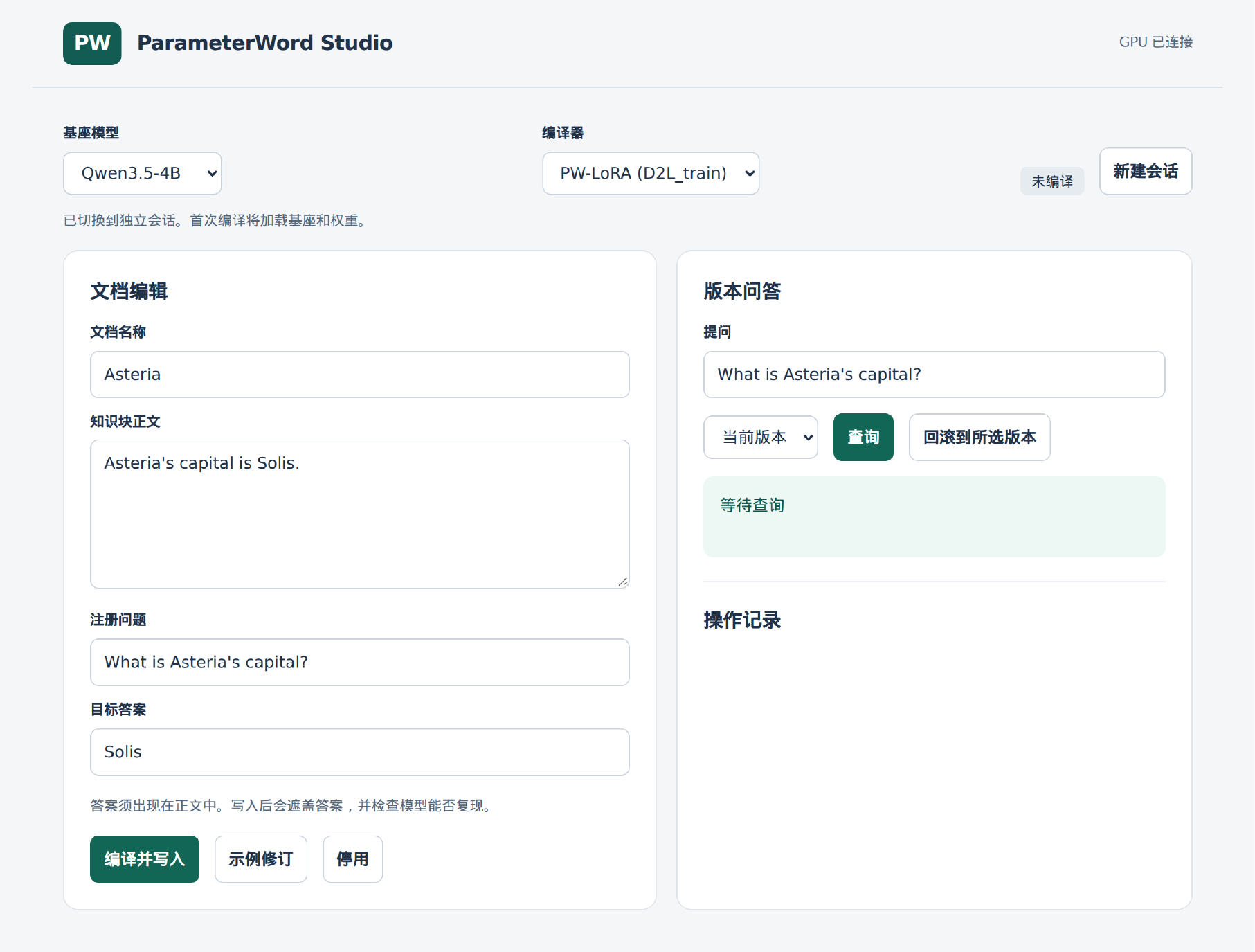}
    \captionof{figure}{Initial draft. The user enters Solis as Asteria's capital and registers the question and target answer before the first write.}
    \label{fig:studio-start}
\end{minipage}\par

\vfill
\noindent\begin{minipage}{\columnwidth}
    \centering\small
    \includegraphics[width=\linewidth]{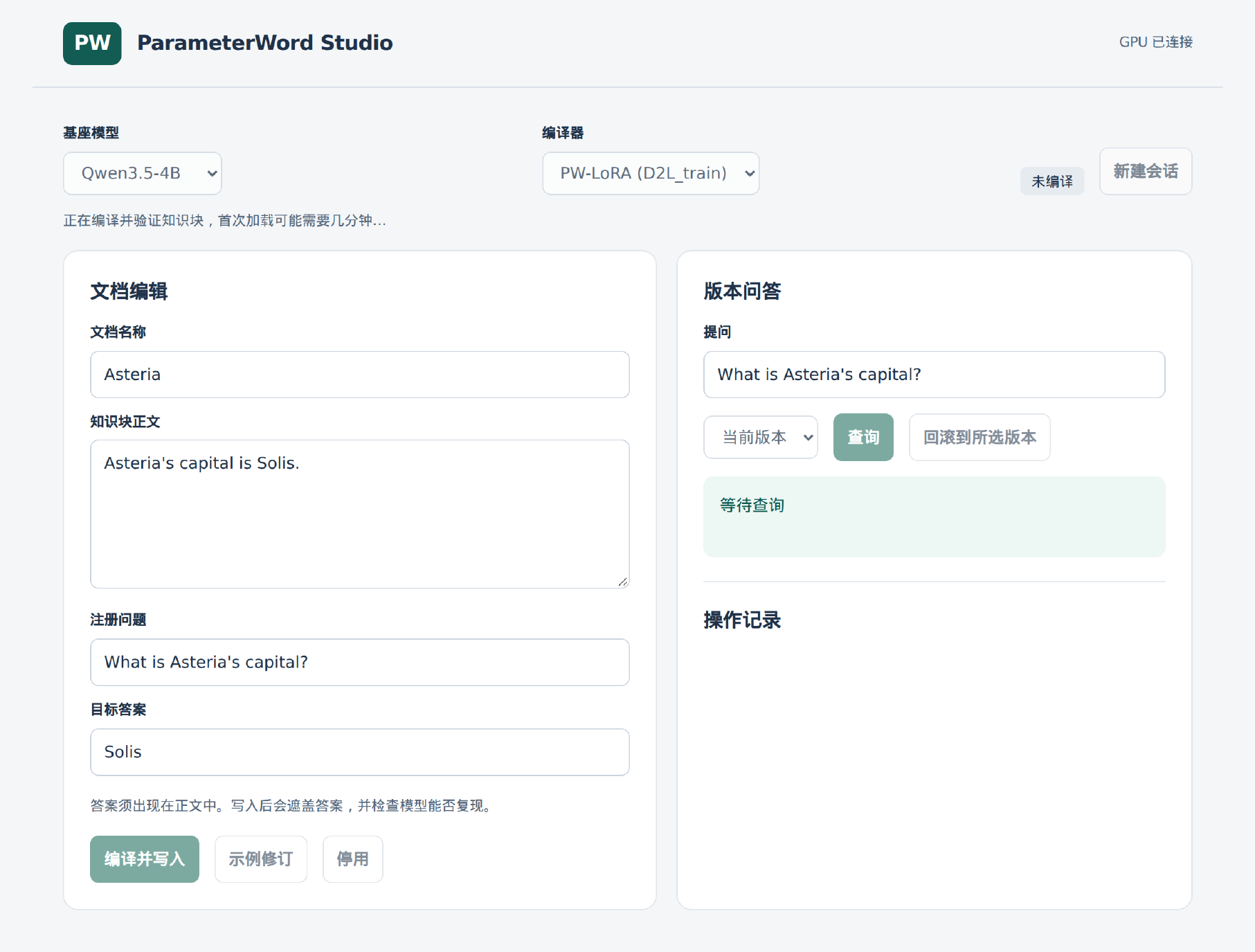}
    \captionof{figure}{First compilation. PW-Studio disables the write controls while the compiler processes the draft.}
    \label{fig:studio-compiling}
\end{minipage}\par

\vfill
\noindent\begin{minipage}{\columnwidth}
    \centering\small
    \includegraphics[width=\linewidth]{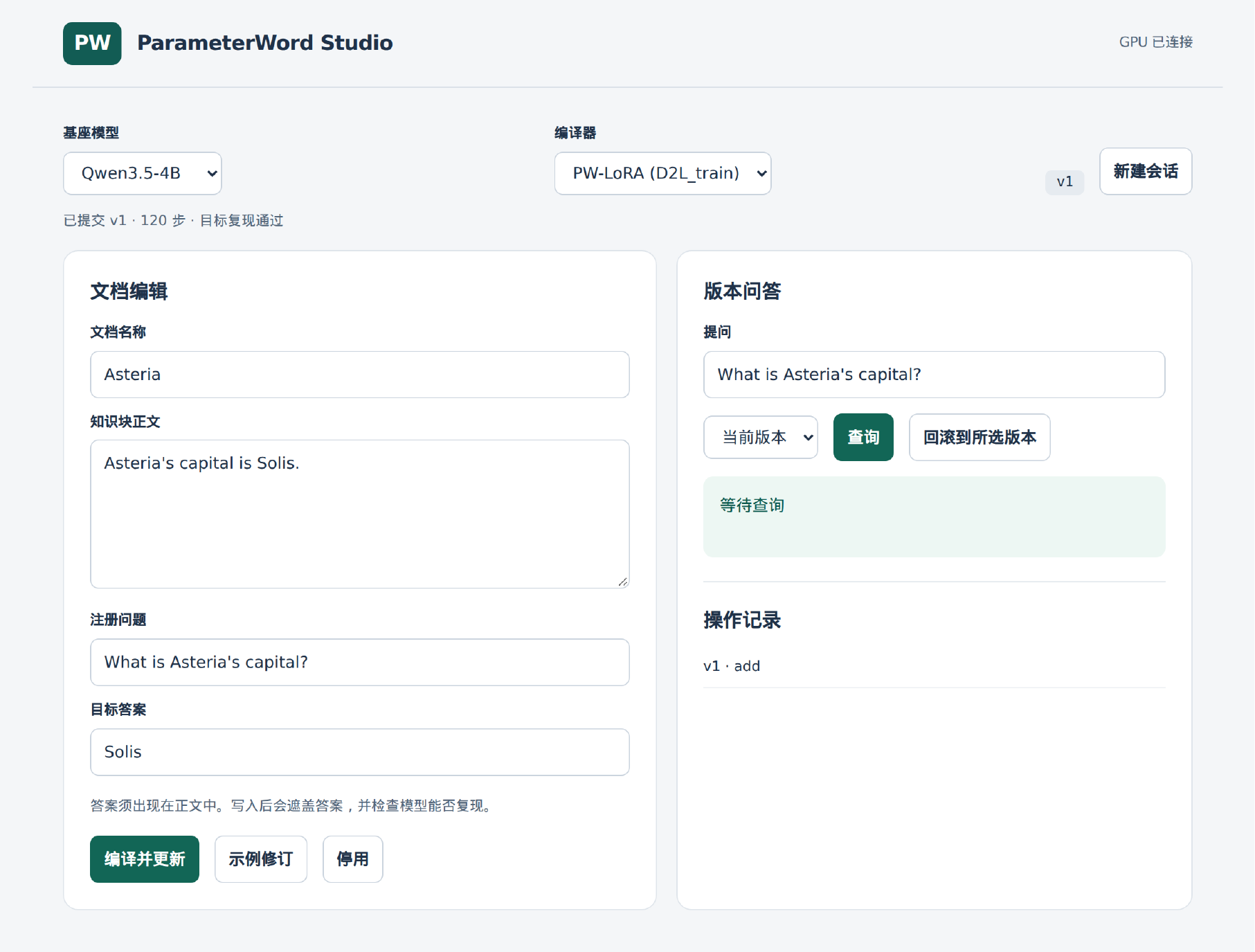}
    \captionof{figure}{First publication. After validation, v1 appears in the toolbar and the log records the initial write.}
    \label{fig:studio-written}
\end{minipage}\par

\clearpage
\noindent\begin{minipage}{\columnwidth}
    \centering\small
    \includegraphics[width=\linewidth]{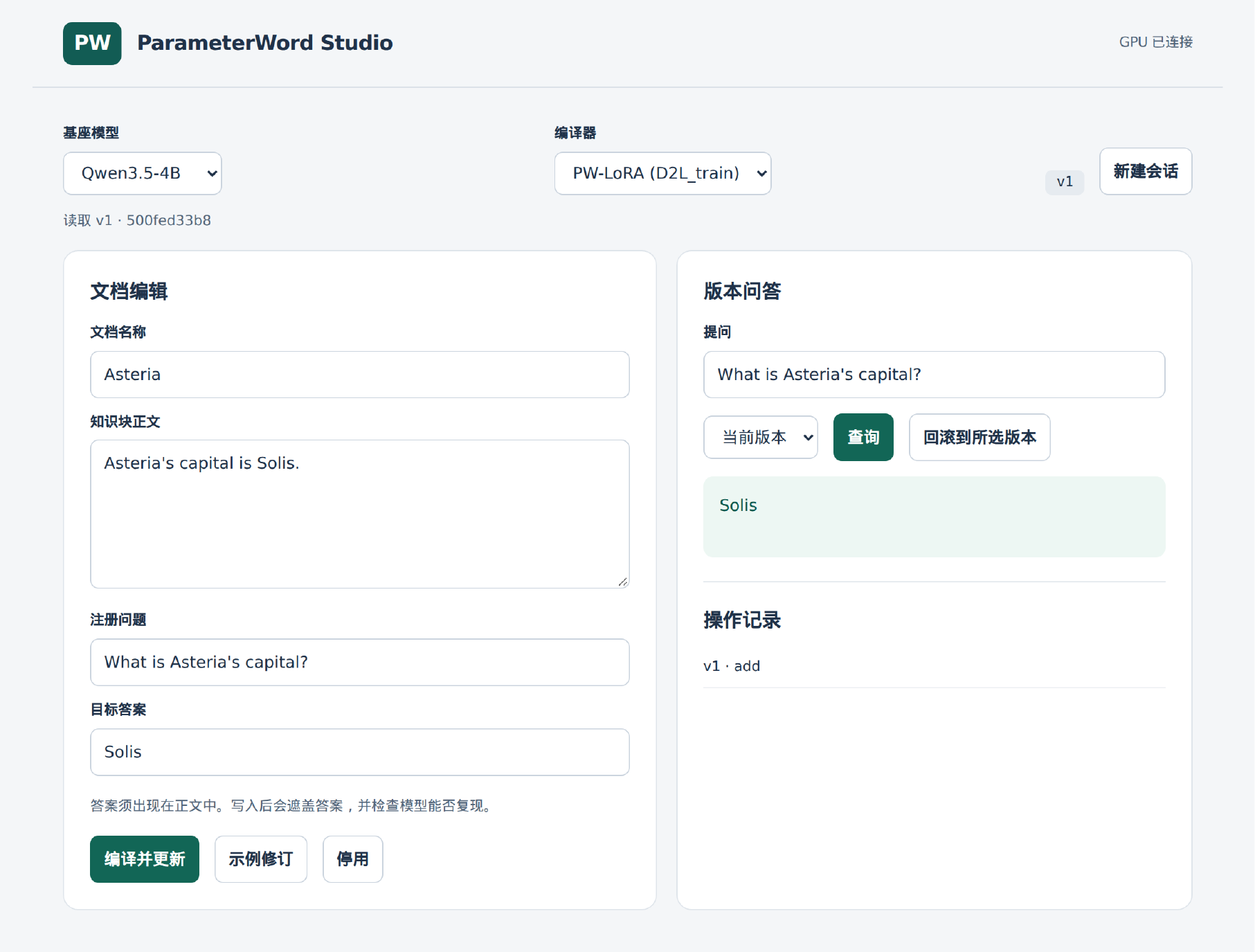}
    \captionof{figure}{Baseline query. Asking for Asteria's capital with v1 current returns Solis.}
    \label{fig:studio-query-v1}
\end{minipage}\par

\vfill
\noindent\begin{minipage}{\columnwidth}
    \centering\small
    \includegraphics[width=\linewidth]{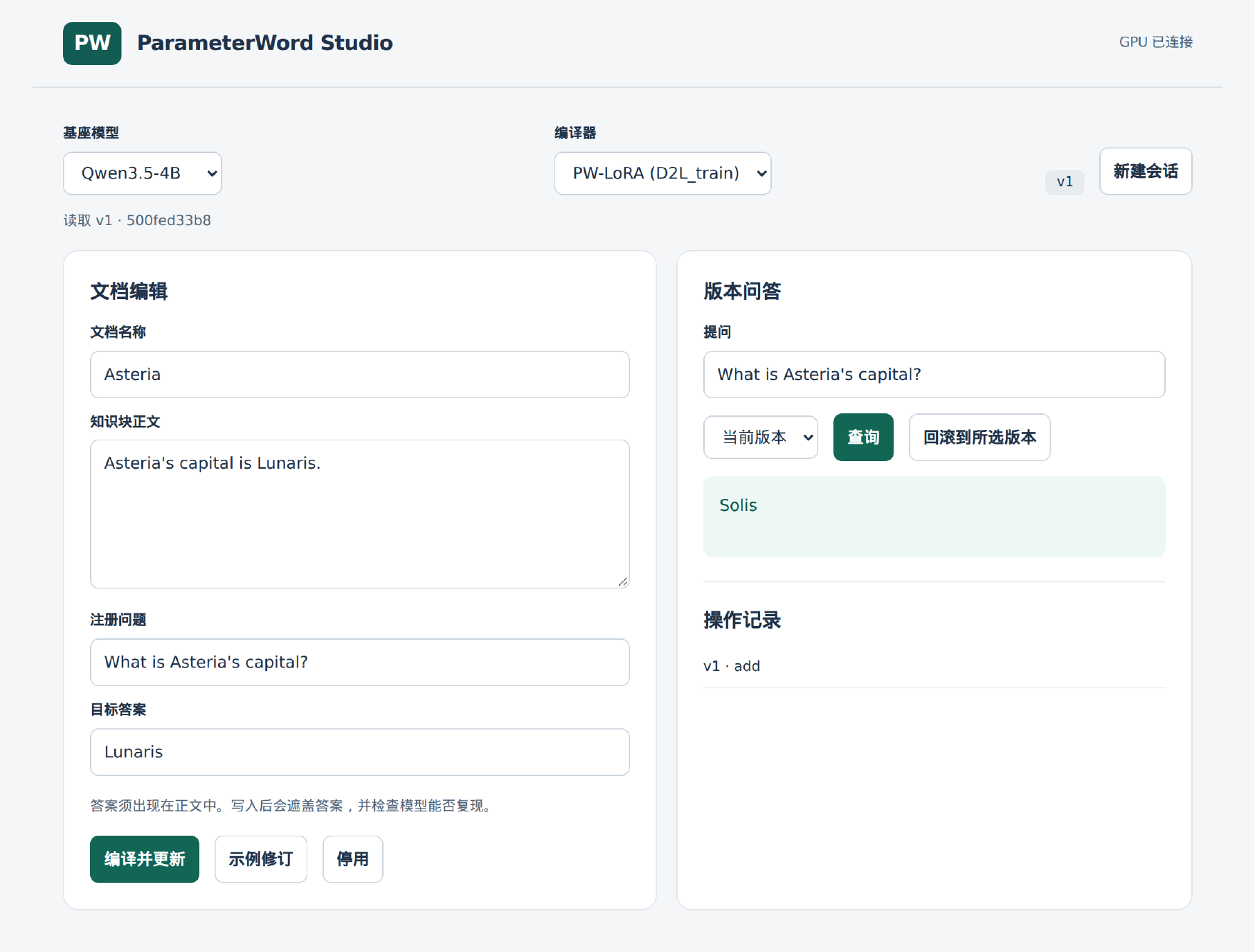}
    \captionof{figure}{Draft revision. The editor now specifies Lunaris, while the answer box still shows Solis from the preceding v1 query.}
    \label{fig:studio-edit}
\end{minipage}\par

\vfill
\noindent\begin{minipage}{\columnwidth}
    \centering\small
    \includegraphics[width=\linewidth]{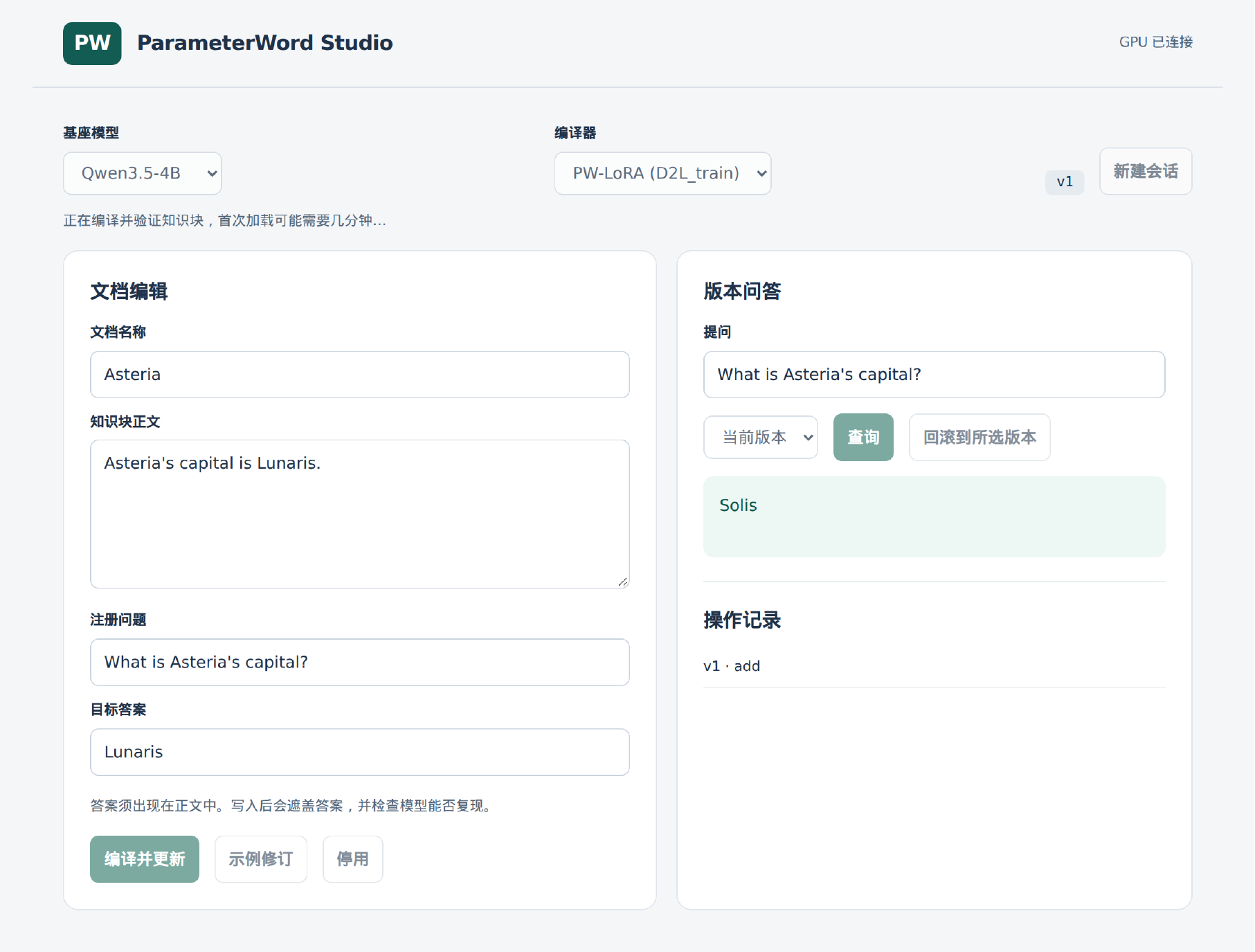}
    \captionof{figure}{Update in progress. The compiler processes the revised fact while v1 remains the current version.}
    \label{fig:studio-updating}
\end{minipage}\par

\newpage
\noindent\begin{minipage}{\columnwidth}
    \centering\small
    \includegraphics[width=\linewidth]{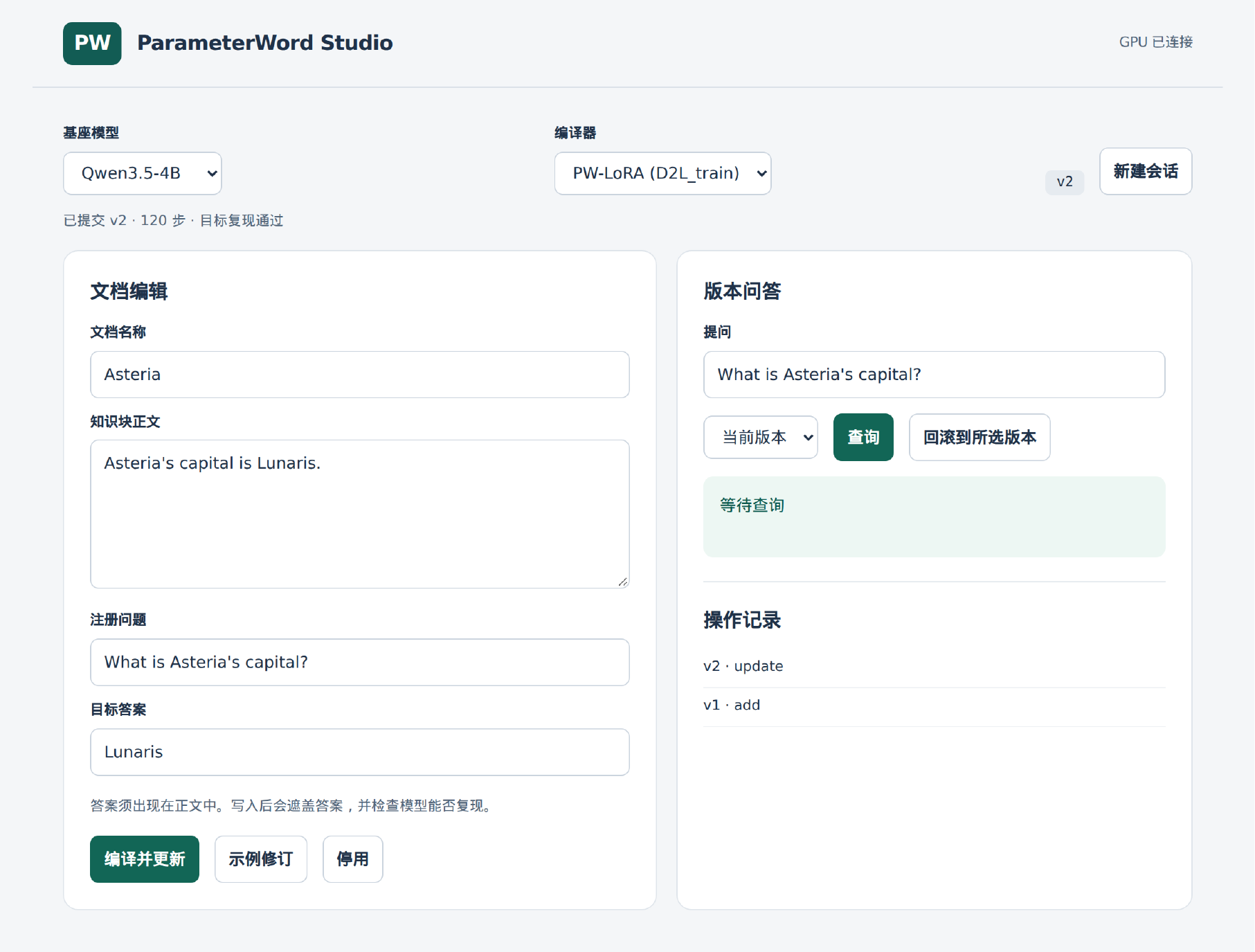}
    \captionof{figure}{Publication of v2. The update passes validation and the log lists both the original write and the revision.}
    \label{fig:studio-published}
\end{minipage}\par

\vfill
\noindent\begin{minipage}{\columnwidth}
    \centering\small
    \includegraphics[width=\linewidth]{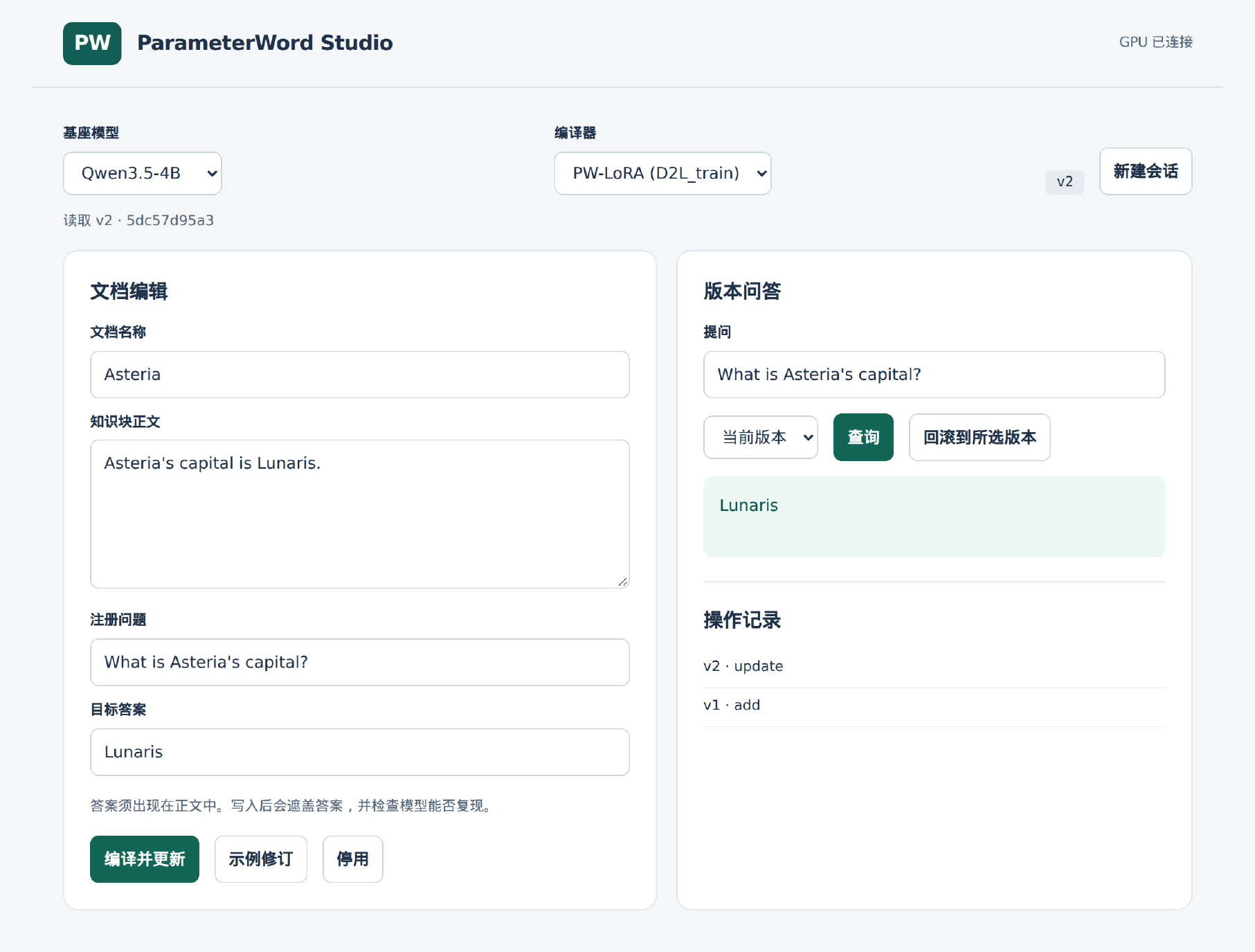}
    \captionof{figure}{Current-version query. Repeating the original question against v2 returns Lunaris.}
    \label{fig:studio-query-v2}
\end{minipage}\par

\vfill
\noindent\begin{minipage}{\columnwidth}
    \centering\small
    \includegraphics[width=\linewidth]{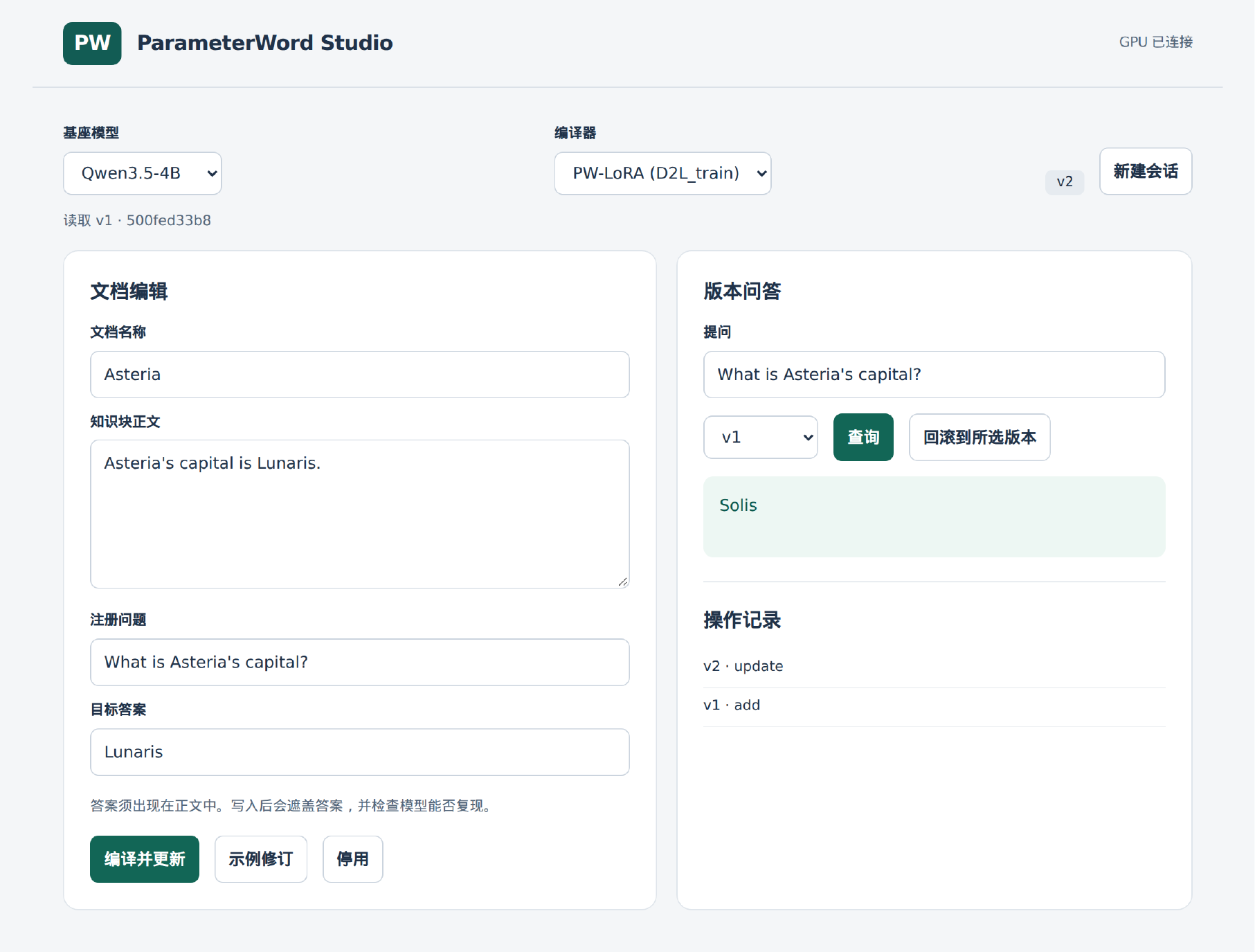}
    \captionof{figure}{Historical query. Selecting v1 returns Solis while the toolbar still identifies v2 as current.}
    \label{fig:studio-history-v1}
\end{minipage}\par

\clearpage
\noindent\begin{minipage}{\columnwidth}
    \centering\small
    \includegraphics[width=\linewidth]{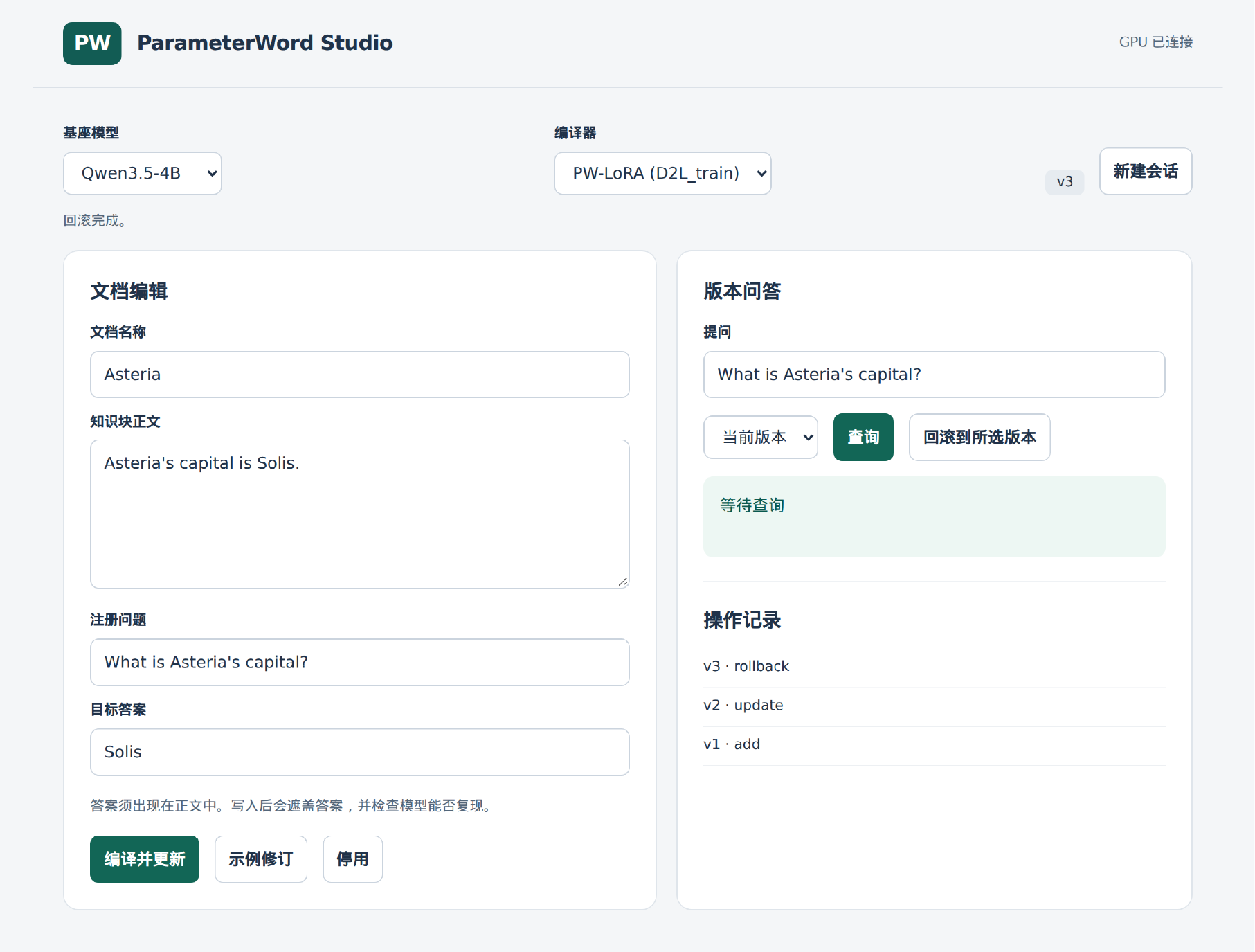}
    \captionof{figure}{Rollback to v1. PW-Studio records the rollback as v3, retaining both earlier versions in the log.}
    \label{fig:studio-rollback}
\end{minipage}\par

\vfill
\noindent\begin{minipage}{\columnwidth}
    \centering\small
    \includegraphics[width=\linewidth]{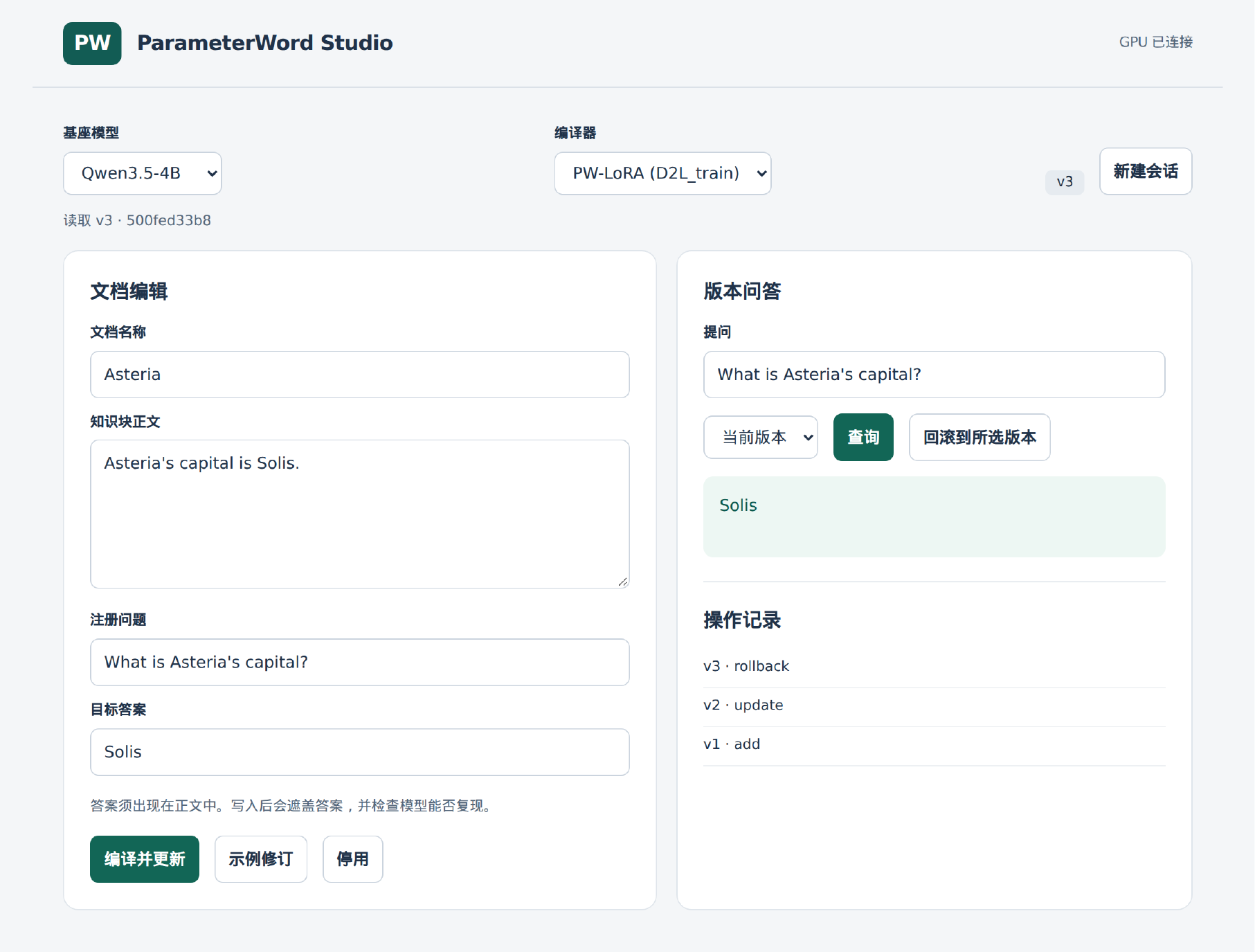}
    \captionof{figure}{Query after rollback. The current version, v3, again answers Solis to the original question.}
    \label{fig:studio-restored}
\end{minipage}\par

\vfill
\noindent\begin{minipage}{\columnwidth}
    \centering\small
    \includegraphics[width=\linewidth]{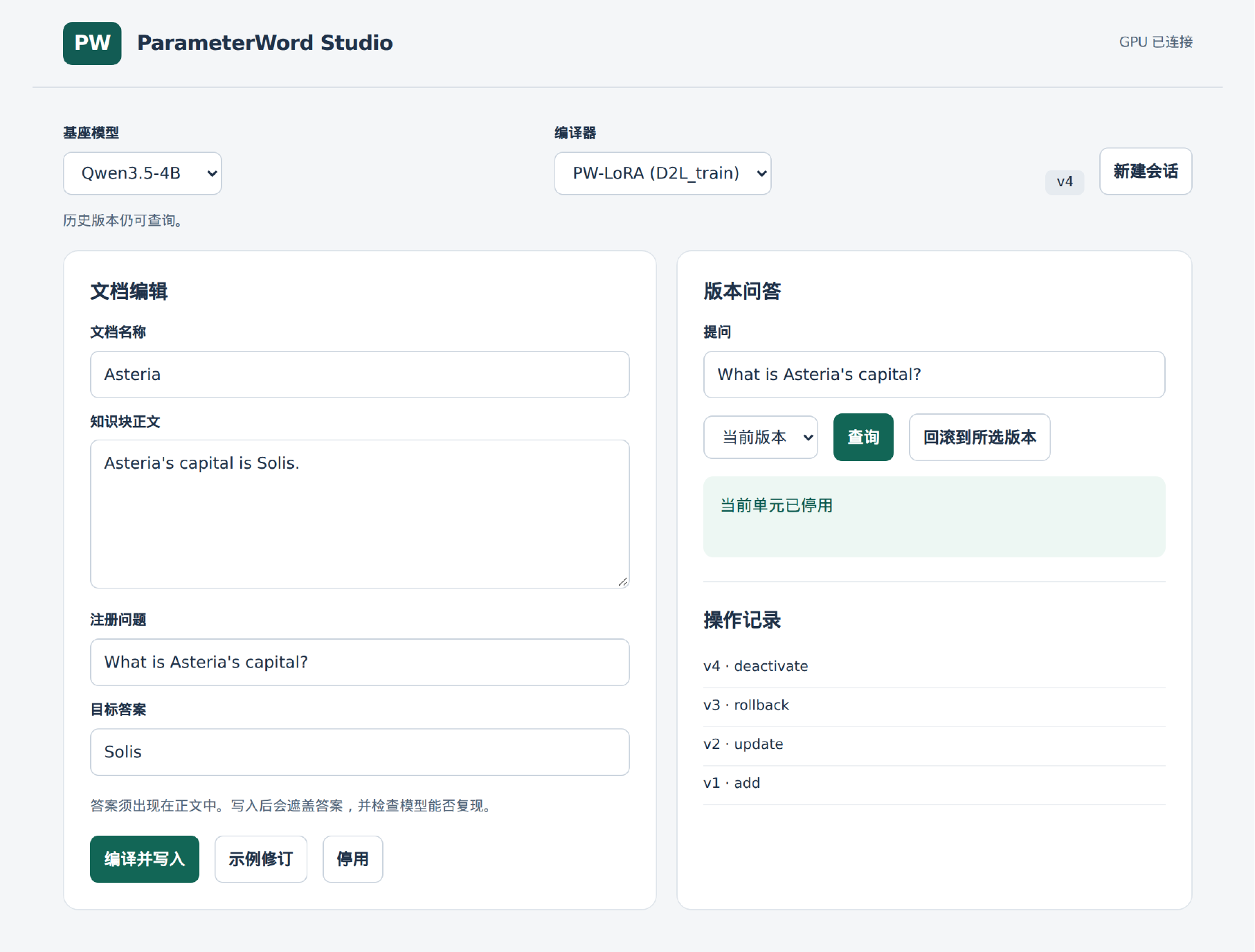}
    \captionof{figure}{Deactivation. The log records the removal of the unit from active use as v4 and retains the earlier operations.}
    \label{fig:studio-deactivate}
\end{minipage}\par

\newpage
\noindent\begin{minipage}{\columnwidth}
    \centering\small
    \includegraphics[width=\linewidth]{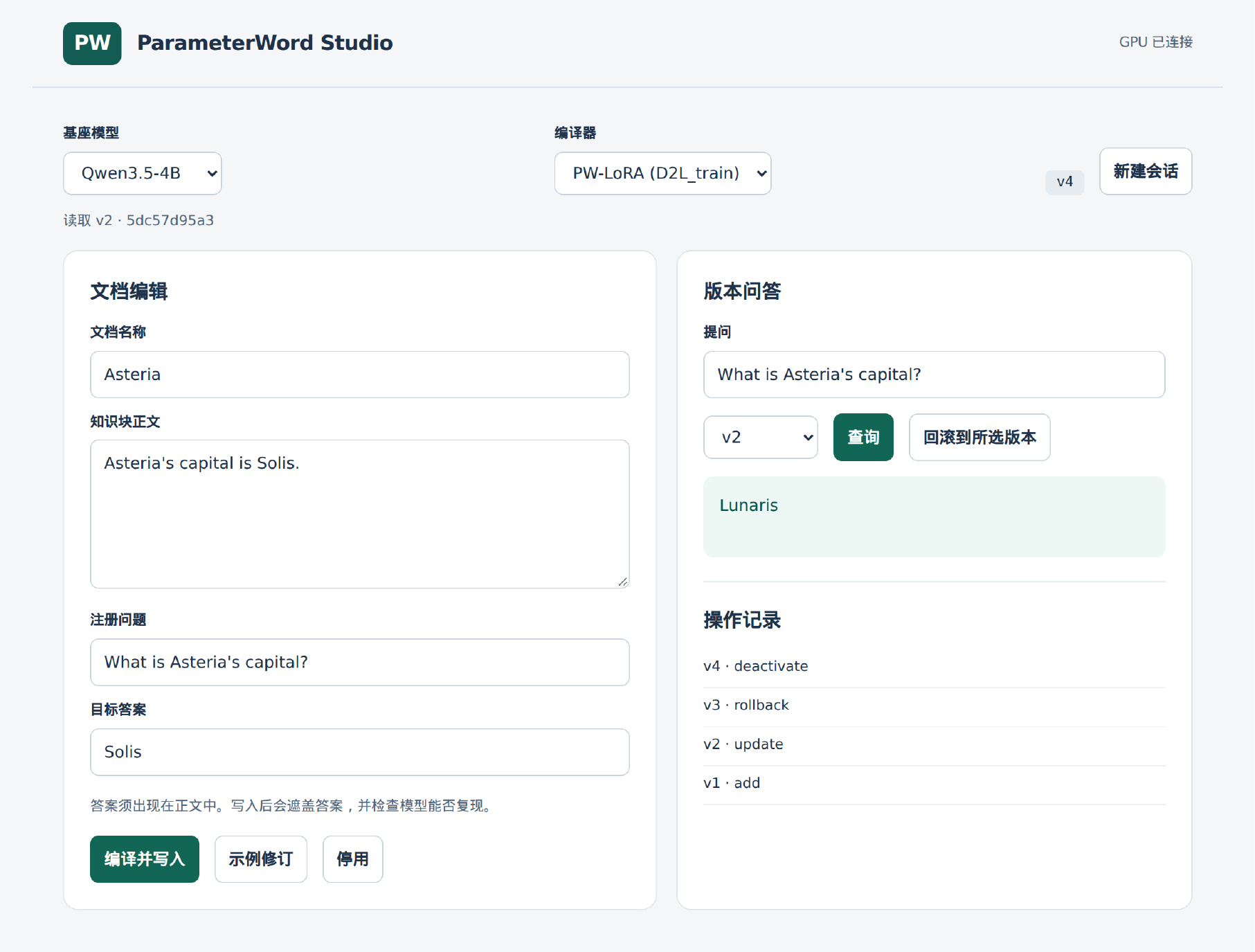}
    \captionof{figure}{Historical access after deactivation. An explicit query to v2 still returns Lunaris with v4 current.}
    \label{fig:studio-archived-v2}
\end{minipage}\par

\vfill
\noindent\begin{minipage}{\columnwidth}
    \centering\small
    \includegraphics[width=\linewidth]{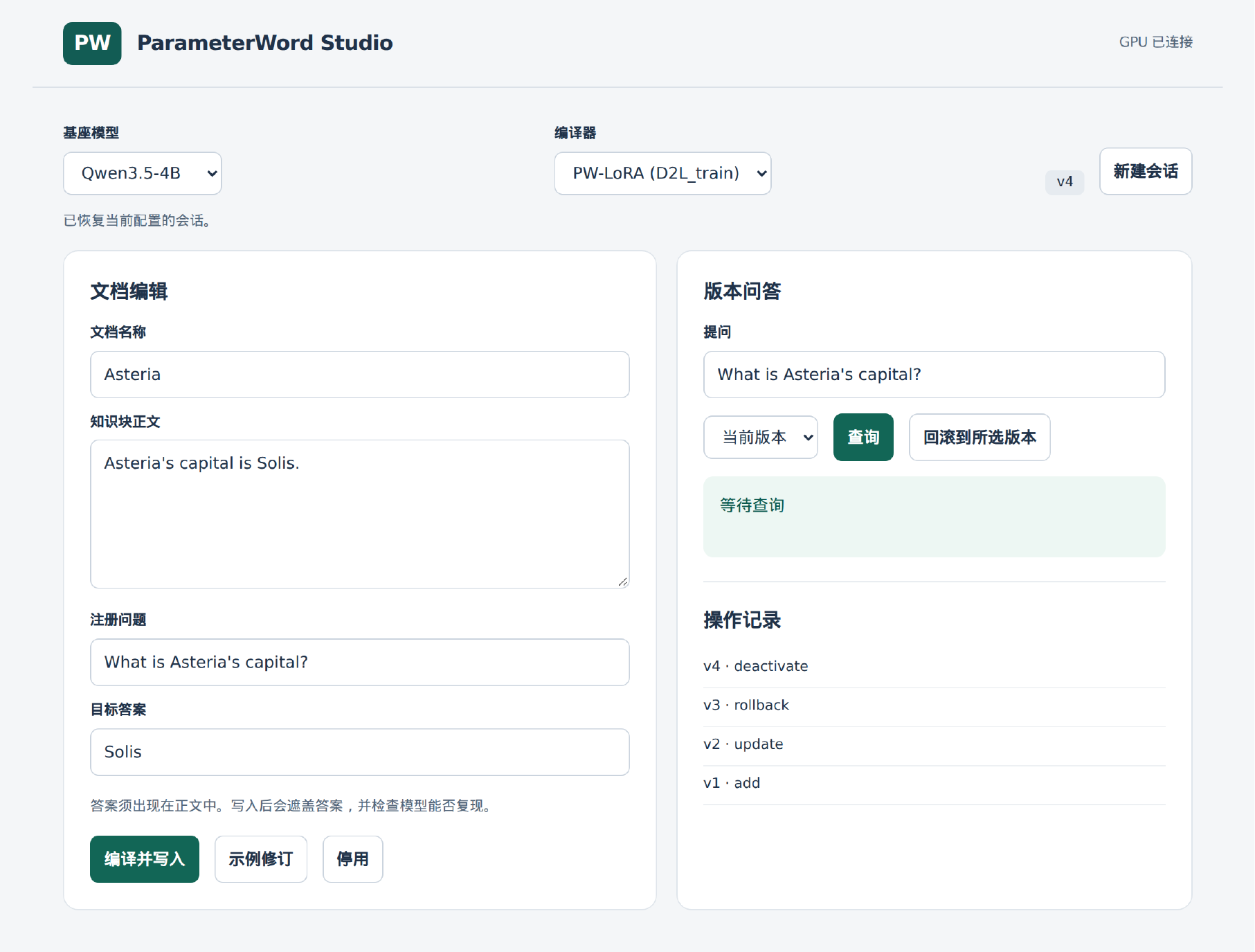}
    \captionof{figure}{Resumed session. Returning to the Asteria configuration restores the v4 session and its operation log.}
    \label{fig:studio-session}
\end{minipage}\par

\vfill
\noindent\begin{minipage}{\columnwidth}
    \centering\small
    \includegraphics[width=\linewidth]{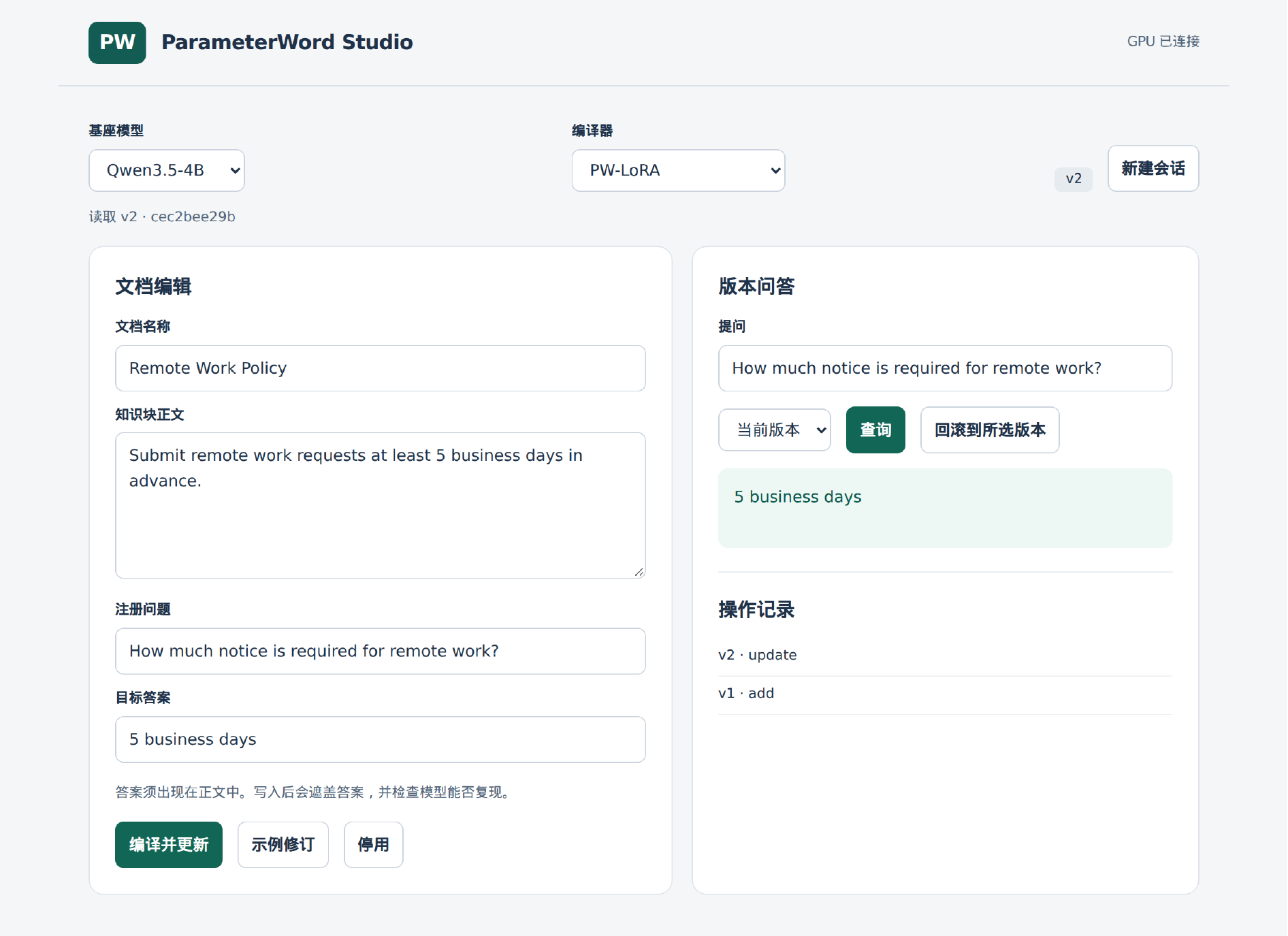}
    \captionof{figure}{Remote Work Policy. In a separate Qwen3.5-4B session with PW-LoRA, the revised policy requires five business days of advance notice. The v2 answer matches the revised text.}
    \label{fig:studio-policy}
\end{minipage}\par

\end{document}